\documentclass[sigconf,10pt,nonacm]{acmart}

\setcopyright{none}
\AtBeginDocument{%
}

\usepackage{amsmath}
\usepackage{siunitx}
\usepackage{algorithmic}
\usepackage{graphicx}
\usepackage{textcomp}
\usepackage{marvosym}
\usepackage{multirow}
\usepackage{subfig}
\usepackage{booktabs}
\usepackage{xcolor}
\usepackage{xspace}
\usepackage{threeparttable}
\usepackage{listings}
\usepackage{tabularx}
\usepackage{enumitem}

\newcommand{\system}{\textsc{FireNav}\xspace}
\newcommand{\infra}{\textsc{FireWorld}\xspace}

\begin{document}

\title[FireNav: A Physics-Grounded Benchmark for Cooperative Multi-Agent Navigation]
{FireNav: A Physics-Grounded Benchmark for Cooperative Multi-Agent Navigation in Dynamic Indoor Fire Environments}

\author{Shengding Liu}
\affiliation{%
  \institution{Michigan State University}
  \city{East Lansing}
  \state{Michigan}
  \country{USA}
}

\author{Bangguo Yu}
\affiliation{%
  \institution{University of Groningen}
  \city{Groningen}
  \country{Netherlands}
}

\author{Jie Ma}
\affiliation{%
  \institution{Wayne State University}
  \city{Detroit}
  \state{Michigan}
  \country{USA}
}

\author{Ming Cao}
\affiliation{%
  \institution{University of Groningen}
  \city{Groningen}
  \country{Netherlands}
}

\author{Yi Zhu}
\authornote{Yi Zhu and Qiben Yan are co-corresponding authors.}
\affiliation{%
  \institution{Wayne State University}
  \city{Detroit}
  \state{Michigan}
  \country{USA}
}

\author{Qiben Yan}
\authornotemark[1]
\affiliation{%
  \institution{Michigan State University}
  \city{East Lansing}
  \state{Michigan}
  \country{USA}
}

\renewcommand{\shortauthors}{Shengding Liu et al.}

\begin{abstract}
Multi-agent robotic systems offer a promising approach to search and rescue in indoor fires, but their systematic design and evaluation remain difficult. Real-world fire experiments are dangerous, expensive, and difficult to carry out, while existing embodied navigation benchmarks primarily target single-agent tasks in static, hazard-free environments. 
To fill in this gap, we present \system, the first physics-grounded benchmark for cooperative multi-agent navigation in dynamic indoor fire environments. Its underlying infrastructure, \infra, automatically transforms static 3D scenes into configurable and reproducible fire environments through semantic scenario generation and lightweight physics-inspired hazard propagation, coupling evolving hazards with multimodal sensor observations. Through model calibration, physical validation, and decoupling hazard propagation from robot control, \infra balances physical fidelity and computational efficiency. Through a category-extensible task construction pipeline, we construct 1,623 ObjectNav and PersonNav episodes across 36 indoor scenes. \system further provides a unified hazard-aware navigation framework integrating multimodal perception, hazard estimation, cooperative global planning, and local risk-aware navigation, with standardized evaluation protocols. Extensive evaluations show that dynamic fire reduces the Success Rate (SR) and Success weighted by Path Length (SPL) of conventional navigation by 39.1\% and 31.2\%, respectively. In comparison, \system improves SR and SPL by 49.5\% and 31.6\% on average under the same fire conditions, while reducing Average Hazard Exposure (AHE) and Severe Hazard Exposure Rate (SHER) by 13.2\% and 11.2\%. Experiments across diverse scenes, fire conditions, and team sizes further demonstrate its robustness, while deployment on two physical quadruped robots shows the practical feasibility of transferring the framework to real-world cooperative search. Dataset, code, and demonstrations are available at \url{https://firenav.github.io/}.

\end{abstract}

\maketitle

\section{INTRODUCTION}
Natural and human-made disasters pose immediate threats to life and infrastructure, demanding rapid, reliable, and coordinated emergency response. In hazardous environments such as indoor fires, high temperature, dense smoke, and structural instability, human intervention becomes extremely dangerous. 
For example, a recent devastating fire in Tai Po, Hong Kong severely impeded human access and situational awareness during the early response phase and became the deadliest fires in Hong Kong in decades~\cite{Grundy2025TaiPoFire}.

\begin{figure}[t]
    \centering
    \includegraphics[width=1.0\linewidth]{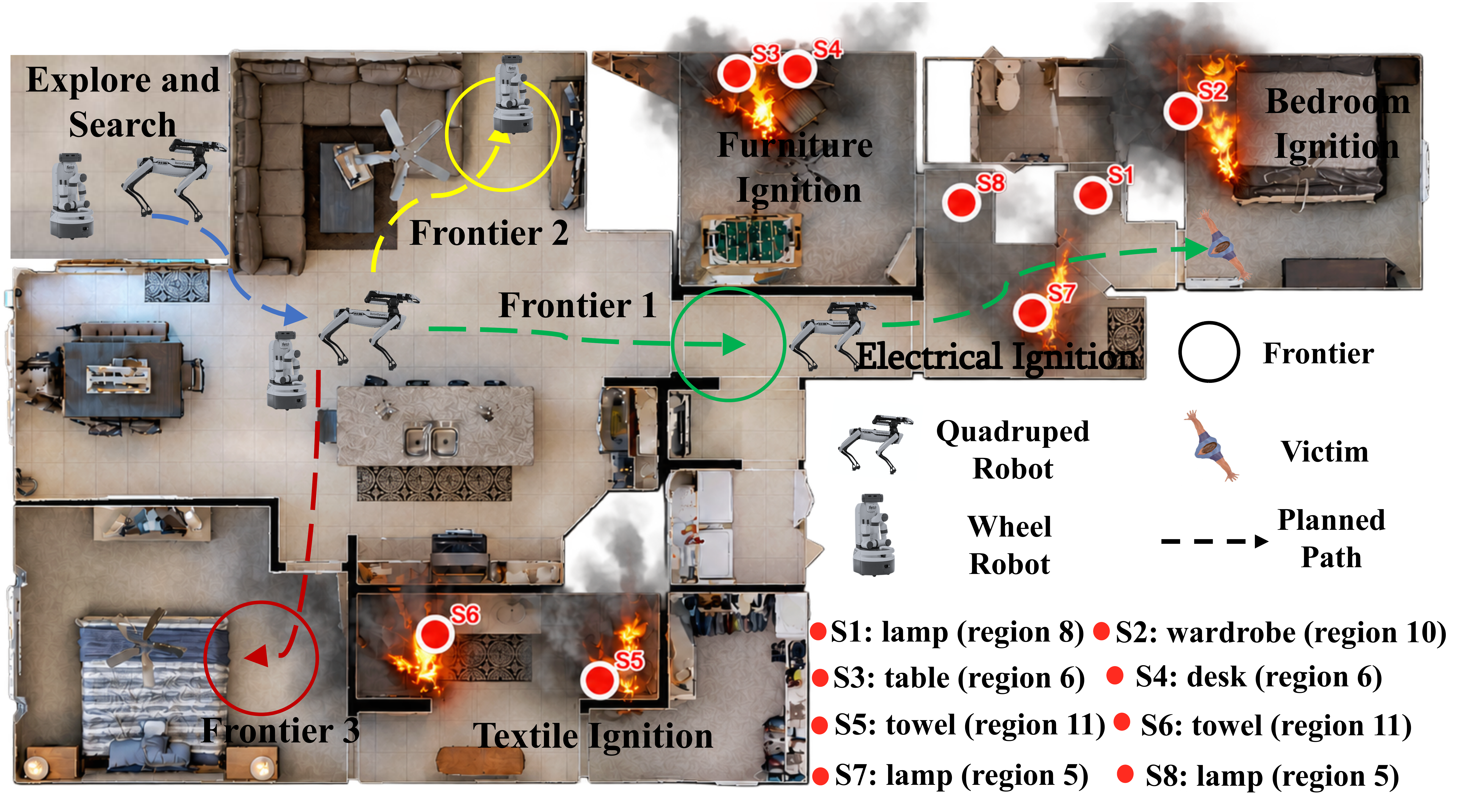}
    \vspace{-20pt}
    \caption{\system for multi-agent search and rescue in indoor fire scenarios.}
    \label{fig:scenario}
    \vspace{-20pt}
\end{figure}

Mobile robots have emerged as a promising alternative for operating in life-threatening environments. By enabling autonomous exploration, hazard perception, and target search under severe perception degradation, robotic systems can provide rapid situational awareness while reducing the risk to human responders and supporting more informed decision-making. However, disaster environments are dynamic and time-critical, making single-robot exploration inefficient. This motivates \emph{multi-agent cooperative search and navigation} as illustrated in Fig.~\ref{fig:scenario}, where multiple robots can explore in parallel, share observations, coordinate their movements, and distribute search tasks to improve coverage and reduce response time.

Realizing this potential requires not only effective coordination algorithms, but also a systematic way to develop and evaluate them under representative disaster conditions. However, conducting experiments in real fire environments is inherently dangerous, expensive, and difficult to control or reproduce. Critical factors such as hazard evolution, smoke density, target locations, and sensing conditions cannot be systematically varied while maintaining identical experimental conditions across different methods.

Despite rapid progress in embodied simulation and multi-agent navigation,
existing navigation benchmarks primarily focus on
single-agent tasks and predominantly static or quasi-static and hazard-free environments~\cite{savva2019habitat,xia2020interactive,khanna2024goatbench,wani2020multion,yokoyama2024ovon,wu2026navverse}. Although some simulation platforms support environment-driven dynamics, disaster scenarios, or multi-agent navigation, these capabilities are typically studied in isolation~\cite{zhou2024hazard,lin2026sentinel,chen2025emos}. As a result, existing benchmarks lack an integrated, physics-grounded framework for scalable fire generation, dynamic hazards, hazard-aware sensing, and cooperative multi-agent navigation. 
Building such a benchmark, however, raises three key research challenges (RCs):

\noindent $\bullet$ \textbf{RC1: How can we construct scalable and reproducible dynamic fire worlds from existing datasets?} Existing embodied simulators provide limited support for dynamic fire simulation. Also, the challenge is not simply to render flames or manually place hazardous regions, but to automatically transform static 3D scenes into diverse and controllable dynamic fire scenarios while preserving the underlying geometry and semantics. 
Moreover, this process must scale beyond a small set of handcrafted scenes to large-scale real-world scene datasets.


\noindent $\bullet$ \textbf{RC2: How can we achieve physics-grounded yet efficient fire hazard simulation while supporting real-time embodied navigation?}
Fire, smoke, and temperature evolve jointly over space and time and directly affect both robot perception and navigation. A practical benchmark must therefore model these dynamics in a physically plausible yet computationally efficient manner, while enabling low-latency synchronization of the evolving hazard with agent observations and actions.


\noindent $\bullet$ \textbf{RC3: How should 
cooperative navigation be systematically designed and evaluated under evolving fire hazards?} Unlike conventional navigation, robots must efficiently coordinate exploration under degraded sensing
while adapting to evolving hazards. This requires a tailored
navigation framework and evaluation protocols that jointly consider task completion, navigation efficiency, and safety.


To address these challenges, we introduce \system, the first physics-grounded and scalable benchmark for multi-agent cooperative search and navigation in dynamic indoor fire environments. \system defines the standardized tasks, evaluation protocols, baseline methods, and is built on  \infra, its underlying infrastructure for dynamic-fire simulation. 

To address \textbf{RC1}, \infra automatically transforms static 3D indoor scenes into configurable and reproducible dynamic fires, using scene semantics and physical priors to guide ignition selection and scenario generation. We further introduce a category-extensible task construction pipeline to build fire-navigation datasets with diverse target categories. 

To address \textbf{RC2},
\infra employs a lightweight physics-inspired voxel model to simulate the evolution of flame, smoke, and temperature, and couples the resulting hazard fields with multimodal sensor synthesis. An offline calibration
and validation loop grounds the shared hazard model in real-fire measurements and high-fidelity fire dynamics simulator (FDS) references. By decoupling hazard propagation from online robot control and leveraging downsampled rendering and GPU-parallelized volume compositing, \infra enables low-latency interaction
with evolving fire hazards.

To address \textbf{RC3}, \system  provides the first unified hazard-aware multi-agent navigation framework and standardized evaluation protocols. It integrates multimodal perception, online hazard estimation, cooperative global planning, and local risk-aware navigation, and supports systematic evaluation of classical, learning-based, and vision language model (VLM)-based global--local planners across diverse scenes and fire conditions. 

Our evaluation yields several key findings. Different planning strategies exhibit distinct performance trade-offs and complementary strengths, while dynamic fire significantly degrades conventional navigation performance, reducing Success Rate (SR) and Success weighted by Path Length (SPL) by 39.1\% and 31.2\%, respectively. Under the same fire conditions, \system improves SR and SPL by 49.5\% and 31.6\% on average, while reducing Average Hazard Exposure (AHE) and Severe Hazard Exposure Rate (SHER) by 13.2\% and 11.2\%. These gains highlight the benefits of multimodal perception and hazard-aware planning and remain consistent across diverse scene scales, fire conditions, team sizes. Deployment on two physical quadruped robots further demonstrates the practical transferability of the framework to real-world cooperative search. The dataset, source code, and videos are available at \textbf{\url{https://firenav.github.io/}}. The contributions of the paper are as follows:

\begin{itemize}
\setlength{\itemsep}{0pt}
\setlength{\topsep}{2pt}
\setlength{\parsep}{0pt}
\setlength{\partopsep}{0pt}    
    \item We develop \infra, a physics-based infrastructure
    that converts static 3D scenes into scalable dynamic fire environments through semantic scenario generation and physics-inspired hazard propagation, coupling evolving hazards with multimodal sensor observations. Through a category-extensible task construction pipeline, we construct a fire-navigation dataset comprising 1,623 ObjectNav and PersonNav episodes across 36 indoor scenes.

    \item We propose \system, the first unified hazard-aware multi-agent
    navigation framework that integrates multimodal perception,
    online hazard estimation, cooperative global planning, and
    local risk-aware navigation, along with standardized evaluation
    protocols for cooperative search under dynamic fire hazards.
        
    \item 
    We conduct a comprehensive evaluation of physical fidelity, computational efficiency, navigation effectiveness and robustness across diverse planners, scenes, fire conditions, and team sizes.
    We further validate our framework on two physical quadruped robots performing cooperative target search.

\end{itemize}

\section{BACKGROUND}
\subsection{Simulation Environment}
\label{sec:background_habitat}

Habitat-Lab is a widely used platform for embodied AI research, providing configurable agents, sensors, action spaces, and standardized interfaces for navigation tasks in photorealistic 3D environments~\cite{savva2019habitat}. Built upon this platform, the Habitat--Matterport 3D (HM3D) dataset provides large-scale reconstructions of real-world indoor environments with diverse layouts and realistic geometry~\cite{ramakrishnan2021hm3d}. HM3DSem further augments HM3D with dense semantic annotations at the object-instance level, enabling agents to reason jointly about scene geometry and semantic content~\cite{yadav2023hm3dsem}. Together, Habitat-Lab and HM3DSem provide realistic indoor geometry and instance-level semantics, providing a foundation for
our benchmark.

\vspace{-10pt}
\subsection{Dynamic Fire Simulation}
\label{sec:Dynamic Fire Simulation and Degraded Sensing}
An indoor fire is an autonomous and continuously evolving physical process. Combustion and heat release drive temperature changes, flame growth, buoyant plume transport, smoke generation, and lateral spreading near ceilings and structural boundaries. High-fidelity fire engineering tools such as the NIST Fire Dynamics Simulator (FDS) model these processes using computational fluid dynamics, numerically solving equations for low-speed, thermally driven flow with an emphasis on heat and smoke transport~\cite{mcgrattan2013fds}. However, their high computational cost hinders direct integration with robotic simulators and limits scalable and reproducible evaluation.


\vspace{-10pt}
\subsection{Multi-Agent Cooperative Navigation}
Multi-agent cooperative navigation extends embodied navigation from a single agent to a team of robots that jointly explore and search an initially unknown environment. By executing actions in parallel and sharing spatial and semantic information, multiple agents can improve environment coverage, reduce search time, and distribute exploration effort across different regions~\cite{burgard2005coordinated,queralta2020sar,visser2013discussion,shen2025enhancing,yu2022maans}. A typical cooperative navigation pipeline therefore consists of three closely coupled components: shared perception and mapping, global task or frontier assignment, and local navigation toward the assigned
targets~\cite{yu2022maans, chen2025emos,yu2026conavgpt, liu2026vulcan}. The shared map provides a common representation of explored space and semantic observations, while global coordination determines where individual agents should navigate to maximize team-level exploration or search efficiency. Each agent then executes its assigned goal using a local planner while periodically updating the shared
representation with newly acquired observations.


\section{BENCHMARK INFRASTRUCTURE}

\begin{figure*}[t]
    \centering
    \includegraphics[width=1.0\textwidth]{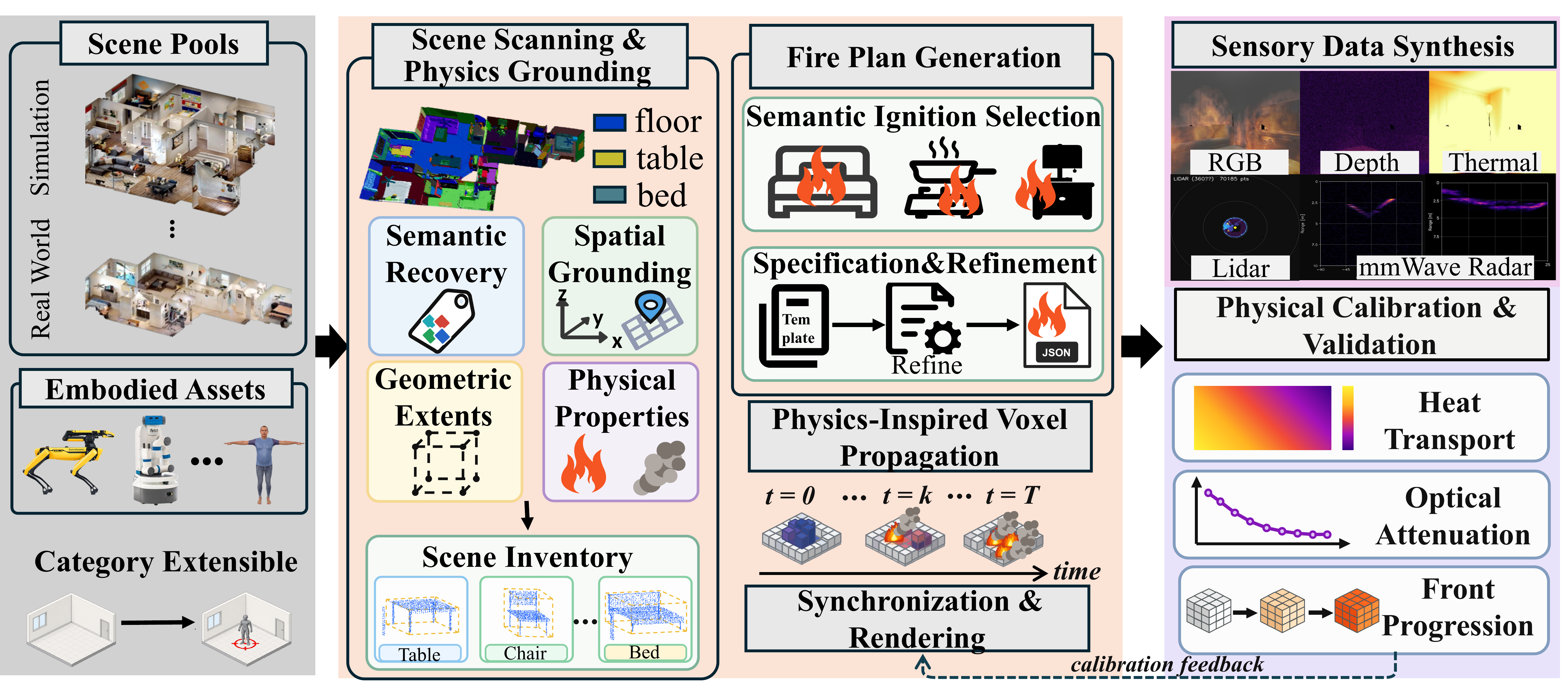}
    \vspace{-20pt}
    \caption{Overview of \infra construction pipeline. 
    Starting from a pool of indoor scenes and embodied assets, the system first performs scene scanning to recover semantic, spatial, geometric, and physical attributes and constructs a scene inventory. Based on this inventory, a fire plan is generated through semantic ignition selection, propagation configuration, and episode-level refinement. The resulting plan drives physics-inspired voxel propagation and synchronized rendering, which are finally used to simulate fire-aware multi-modal observations.
    }
    \label{fig:FireWorld-pipeline}
    \vspace{-10pt}
\end{figure*}

In this section, we describe \infra, the underlying infrastructure
of \system for constructing physics-grounded, scalable, and
category-extensible fire-navigation environments.
As illustrated in Fig.~\ref{fig:FireWorld-pipeline},
\infra extends conventional ObjectGoal Navigation along three
dimensions: (1) dynamic fire world generation with physical
calibration, validation, and efficient rendering;
(2) multimodal sensor synthesis coupled with evolving hazards;
and (3) category-extensible task construction supporting both
scene-native and externally instantiated targets while preserving the original evaluation protocol.

%
\vspace{-5pt}
\subsection{FireWorld Construction}
\subsubsection{Scene Parsing and Physical Property Grounding}
\label{sec:FireWorld-scene-parsing}
The objective of this stage is to construct a spatially grounded scene
representation that provides the semantic, geometric, and physical
information required for subsequent fire-scenario generation. Given a
semantically annotated 3D scene, we build an instance-level inventory
$\mathcal{O}$ in which each object is associated with its semantic category,
3D extent, floor assignment, and material-dependent fire properties.
Specifically, semantic object instances are recovered from the scene
annotations by aggregating labeled mesh geometry at the instance level.
Each instance is transformed into the simulator coordinate frame, localized
using an axis-aligned bounding box, and assigned to the corresponding floor
according to its vertical extent. Structural instances, such as walls,
floors, and ceilings, are separately rasterized into a voxelized occupancy
mask to constrain fire propagation across solid boundaries. Finally, each
semantic category is associated with fire-relevant material properties,
including flammability and smoke yield, which subsequently condition
ignition selection, flame propagation, and smoke generation.

\subsubsection{Fire Plan Generation}
\label{sec:FireWorld-plan-generation}

Given the scene inventory \(\mathcal{O}\), fire-scenario type \(c\), intensity level \(q\), and random seed \(s\), \infra generates a machine-readable fire plan
\(\Pi=f_{\mathrm{plan}}(\mathcal{O};c,q,s)
=(\mathcal{I},\boldsymbol{\theta}_{\mathrm{prop}})\), where \(\mathcal{I}\) denotes the set of ignition sources
and \(\boldsymbol{\theta}_{\mathrm{prop}}\) specifies the propagation parameters. Guided by semantic and
physical priors, the plan specifies \emph{when and where} fires are introduced and \emph{how} they propagate,
jointly controlling ignition placement, hazard severity, and episode difficulty.

Rather than placing ignition sources at random, \infra uses scene semantics and material properties to generate physically plausible ignition configurations. Primary ignition objects are selected according to their semantic relevance and material-dependent flammability, while additional sources favor spatially related combustible objects. This allows the same procedure to generate semantically coherent yet diverse fire scenarios across different indoor scenes. We provide four representative fire-scenario templates, each specifying preferred and fallback ignition-object categories. Each template can further be instantiated with one of three intensity presets, which determines a consistent set of source and propagation parameters controlling the evolution of flame, smoke, and temperature. To further construct challenging yet solvable navigation scenarios, we optionally refine automatically-generated fire plans at the episode level. For each fixed episode, we preserve the original start and goal, and then select combustible objects near the risk-free shortest path as candidate ignition sources. We search for fire plans that make the nominal shortest path hazardous while keeping a moderately longer, topologically distinct route safe and goal-reachable. 
Detailed ignition sampling, template configuration, and refinement procedures, together with representative scene visualizations are provided in Appendix~\ref{app_fire_templates}.

\subsubsection{Physics-Inspired Voxel Propagation}
\label{sec:FireWorld-voxel-propagation}
Given a generated fire plan, \infra evolves the spatial fire state on a three-dimensional voxel grid using a lightweight physics-inspired propagation model. In particular, the propagation model consists of three stages: (i) heat and smoke transport, (ii) combustion and local flame spread, and (iii) dissipation and source forcing. First, heat diffuses to nearby free-space voxels, while buoyancy drives hot air and smoke upward and induces lateral spreading near ceilings; structural elements constrain transport across solid boundaries. Second, combustible voxels ignite once sufficient fuel and temperature conditions are met, consume fuel, and generate additional heat, flame, and smoke, allowing fire to spread to nearby combustible regions. Finally, away from active sources, flame and smoke decay and temperature relaxes toward ambient conditions, whereas fire-plan ignition sources provide sustained forcing for their prescribed durations. Together, these mechanisms produce spatially structured and time-varying hazard fields while remaining lightweight enough for scalable benchmark generation. Detailed numerical update rules and simulation parameters are provided in Appendix~\ref{app_fire_simulation}.

\subsubsection{Fire-World Synchronization and Rendering}
\label{sec:fire_world_rendering_obervation}

\begin{figure}[t]
\centering
\includegraphics[width=\columnwidth]{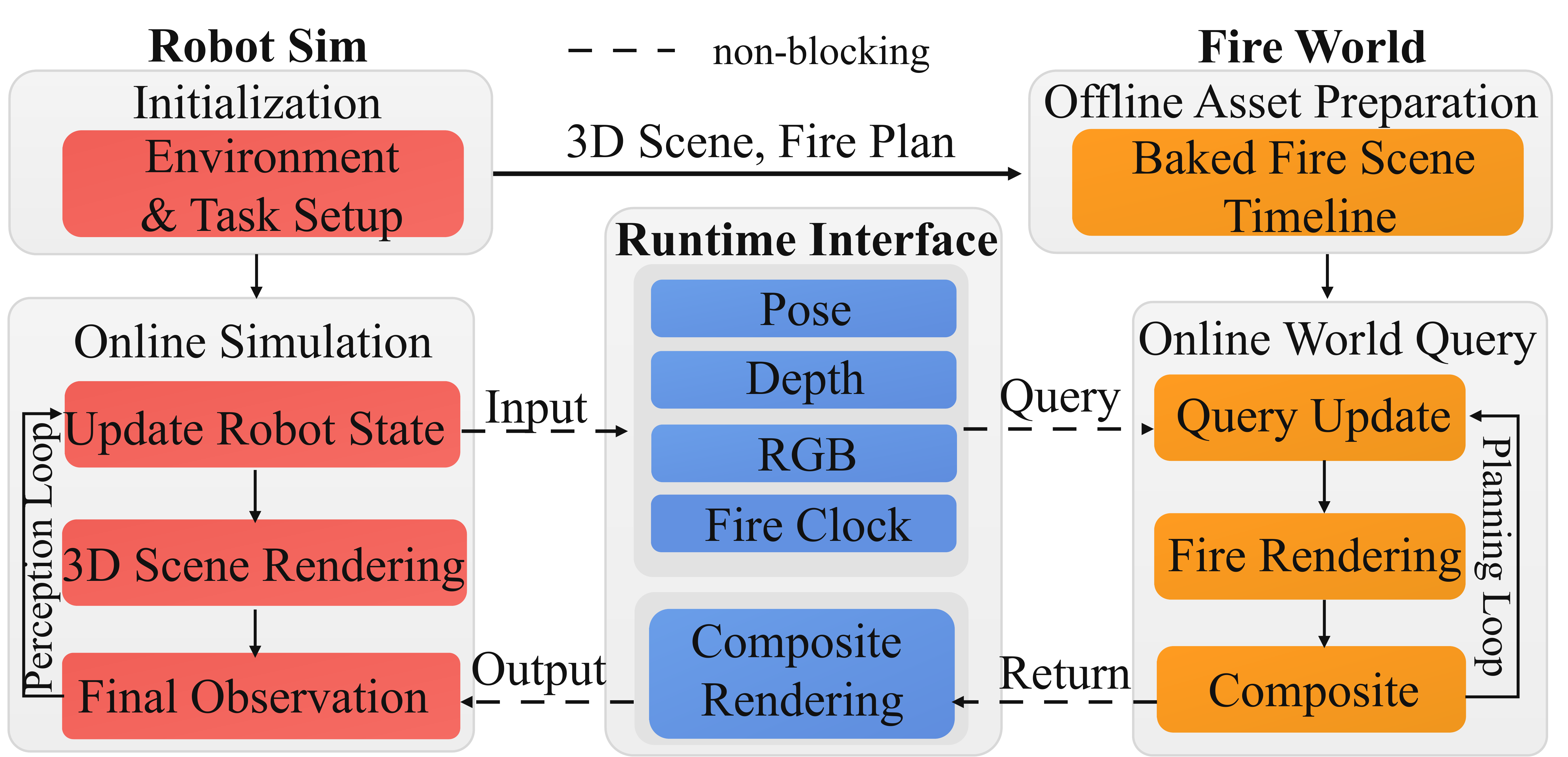}
\vspace{-20pt}
\caption{\infra: a plugin-based synchronization and rendering service.}
\label{fig:fire_world_rendering_obervation}
\vspace{-20pt}
\end{figure}

As illustrated in Fig.~\ref{fig:fire_world_rendering_obervation}, \infra decouples computationally intensive fire propagation from online robot simulation. During initialization, the 3D scene and fire plan are processed offline to generate a time-indexed fire-scene timeline containing the evolving flame, smoke, and temperature fields. During online navigation, the robot updates its current pose, clean RGB-D observations, along with a synchronized fire clock through a lightweight runtime interface. Based on the fire clock and robot viewpoint, \infra queries the corresponding hazard state, renders the visible fire and smoke, and composites the resulting hazard layers with the clean scene rendering to produce the final fire-aware observation. The composite observation is then returned to the robot simulator for subsequent perception and planning, forming a closed interaction loop between the robot simulation and \infra. 

For online hazard rendering, \infra adopts forward volume rendering over the retrieved 3D hazard state. Camera rays are marched through the hazard volume and composited front-to-back using an emission--absorption model~\cite{max1995optical}, where smoke attenuates the background scene and flame contributes self-emissive radiance. To reduce rendering cost, ray marching is performed at a downsampled resolution and the resulting hazard layers are upsampled before compositing. To improve visual realism without altering the underlying hazard state, we further apply rendering-only flame appearance controls, including temporal flickering, boundary irregularity, color variation, and animation speed~\cite{lamorlette2002structural,nguyen2002physically}. The ray-marching and compositing operations are parallelized on the GPU, enabling efficient per-pixel hazard sampling and blending. 


\subsubsection{Model Calibration and Physical Validation}
\label{sec:physical_fidelity}
After generating \infra, we validate and calibrate the hazard models of \infra using experimental measurements and high-fidelity FDS along three dimensions: \emph{heat transport}, \emph{optical attenuation}, and \emph{material-front progression}. We calibrate the thermal and smoke-transport components of the shared hazard model against experimental temperature and transmittance measurements, then evaluate the fixed model using held-out real-fire measurements and high-fidelity FDS references. Material response is assessed separately by comparing front progression with FDS under prescribed thermal histories. Reference comparisons on the calibration data guide parameter refinement, forming an offline loop between hazard generation, physical comparison, and model calibration. Updates to this shared model carry through to the hazard fields and multimodal observations used in navigation.

\subsection{Fire Sensor Data Synthesis}
\label{sec:FireWorld-sensor-model}
Although high-fidelity sensor simulation is not our focus, our sensor models generate physically plausible observations. Our sensor data synthesis draws on physical principles and empirical studies. All modalities are synthesized from the same synchronized fire state, ensuring spatially and temporally consistent observations. RGB images combine the clean simulator view with the volumetrically rendered smoke and flame fields described in Sec.~\ref{sec:fire_world_rendering_obervation}. Depth observations are progressively degraded with increasing smoke density through range-dependent noise, invalid measurements, and dropout, reflecting the reduced reliability of optical ranging in fire-smoke environments~\cite{starr2014sensors}. Thermal images are generated by projecting the simulated temperature field into the camera view and mapping it to the sensor image domain with bounded noise and dynamic-range normalization. Finally, mmWave radar is simulated as a smoke-resilient geometric sensing modality. We first construct a clean LiDAR-like point cloud by stitching depth observations from multiple yaw-oriented depth cameras to provide a $360^\circ$ view of the surrounding scene. This dense geometric point cloud is then spatially and angularly downsampled to approximate the angular resolution and point density of a single-chip mmWave radar within a predefined radar field of view, yielding a radar-like point-cloud observation. The resulting representation preserves the underlying scene geometry while reflecting the characteristic sparsity of mmWave sensing~\cite{lu2020see,prabhakara2023high}. Our modular interface also allows high-fidelity sensor models to be incorporated. Representative simulated observations are provided in Appendix~\ref{app_fire_sensor_simulation}.

\subsection{Category-Extensible ObjectNav Task Construction}
\label{category_extensible_task_construction}
\begin{figure}[t]
    \centering
    \includegraphics[width=\columnwidth]{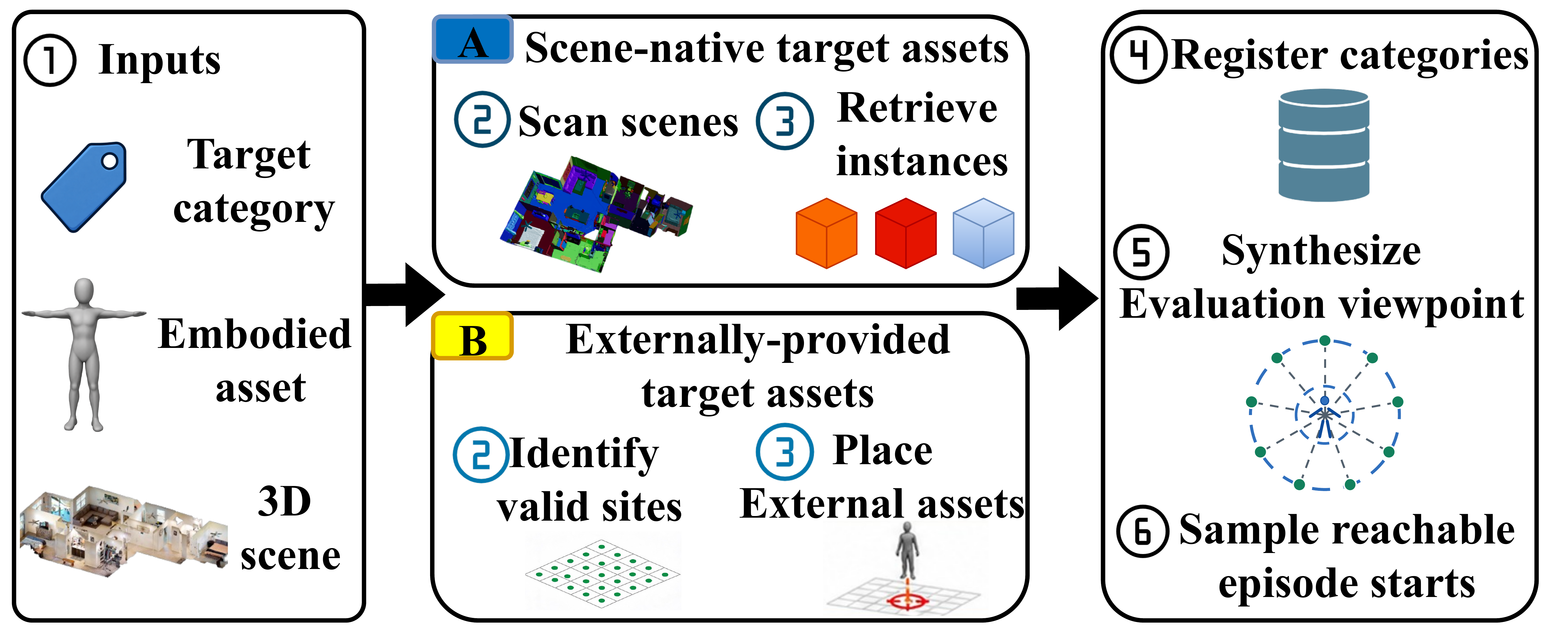}
    \vspace{-20pt}
    \caption{Category-extensible ObjectNav task construction pipeline.}
    \label{fig:category_extensible_objectnav}
    \vspace{-15pt}
\end{figure}

To support human search-and-rescue tasks, we need to introduce  humanoid targets that are not originally present in existing navigation scenes and construct corresponding navigation episodes. We therefore propose \emph{category-extensible ObjectNav}, where new semantic categories together with their embodied assets can be added to existing scenes while preserving the standard ObjectGoal observation, action, and evaluation interfaces. Fig.~\ref{fig:category_extensible_objectnav} illustrates the resulting construction pipeline, which converts both scene-native semantic objects and externally supplied embodied assets into simulator-compatible ObjectGoal episodes. For scene-native targets, the pipeline retrieves valid object instances from the scene inventory \(\mathcal{O}\); for externally supplied targets, it first identifies navigable and collision-free placement locations and instantiates the corresponding assets. Both target types are then registered under a unified semantic category space, followed by the generation of valid evaluation viewpoints and reachable episode starts. This allows scene-native and newly introduced categories to share the same episode-generation and navigation protocol. We instantiate this pipeline with humanoid assets to incorporate the \emph{person} category and construct the PersonNav dataset, without requiring task-specific modifications to the downstream navigation framework. Detailed construction and evaluation procedures are provided in Appendix~\ref{app:personnav}.

\section{TASK}
We consider a \emph{multi-agent search-and-rescue (SAR)} navigation
task in dynamic indoor fire environments, where a team of robots
jointly explores an unknown scene, locates victims or mission-critical
objects, and avoids evolving hazards.
Let \(\mathcal{S}=\{s_1,\ldots,s_K\}\) denote the set of fire-affected
indoor scenes and \(\mathcal{C}=\{c_1,\ldots,c_m\}\) the set of target
categories (e.g., \emph{human}, \emph{fire extinguisher}).
Unlike benchmarks with a fixed goal vocabulary, our task supports
new target categories and their embodied assets while preserving
the original observation space, action space, planner interface,
and evaluation protocol. We refer to this task as
\emph{category-extensible ObjectNav}.

In each episode, \(N\) robots \(\mathcal{R}=\{r_1,\ldots,r_N\}\)
are deployed in a scene \(s_i\in\mathcal{S}\) from a shared starting
position \(\mathbf{p}_i\), with initial headings evenly distributed
over \(360^\circ\) in our experiments.
All robots share the same target category \(c_i\in\mathcal{C}\).
An episode is defined as
\(\mathcal{T}_i=(N,s_i,c_i,\mathbf{p}_i)\).

The observation space \(\mathcal{O}\) comprises RGB, depth, thermal,
and mmWave radar observations, providing complementary visual,
geometric, and smoke-resilient sensing.
The action space \(\mathcal{A}\) consists of six discrete actions:
\{\texttt{move\_forward}, \texttt{turn\_left}, \texttt{turn\_right},
\texttt{look\_up}, \texttt{look\_down}, \texttt{stop}\}.
Forward motion advances the robot by \(0.25\,\mathrm{m}\), while
each rotation changes its orientation by \(30^\circ\).
At each step \(t\), robot \(r_j\) receives an observation
\(o_t^j\in\mathcal{O}\) and executes an action \(a_t^j\in\mathcal{A}\)
based on its observation history and shared team information.
An episode is successful if at least one robot reaches within
\(0.2\,\mathrm{m}\) of a valid target instance and all robots remain
within survivable hazard limits throughout the episode.
The task thus evaluates cooperative navigation in terms of task
completion, navigation efficiency, and safety under evolving hazards.

\section{EVALUATION METHODOLOGY}

\begin{figure}[t]
  \centering
  \includegraphics[width=\columnwidth]{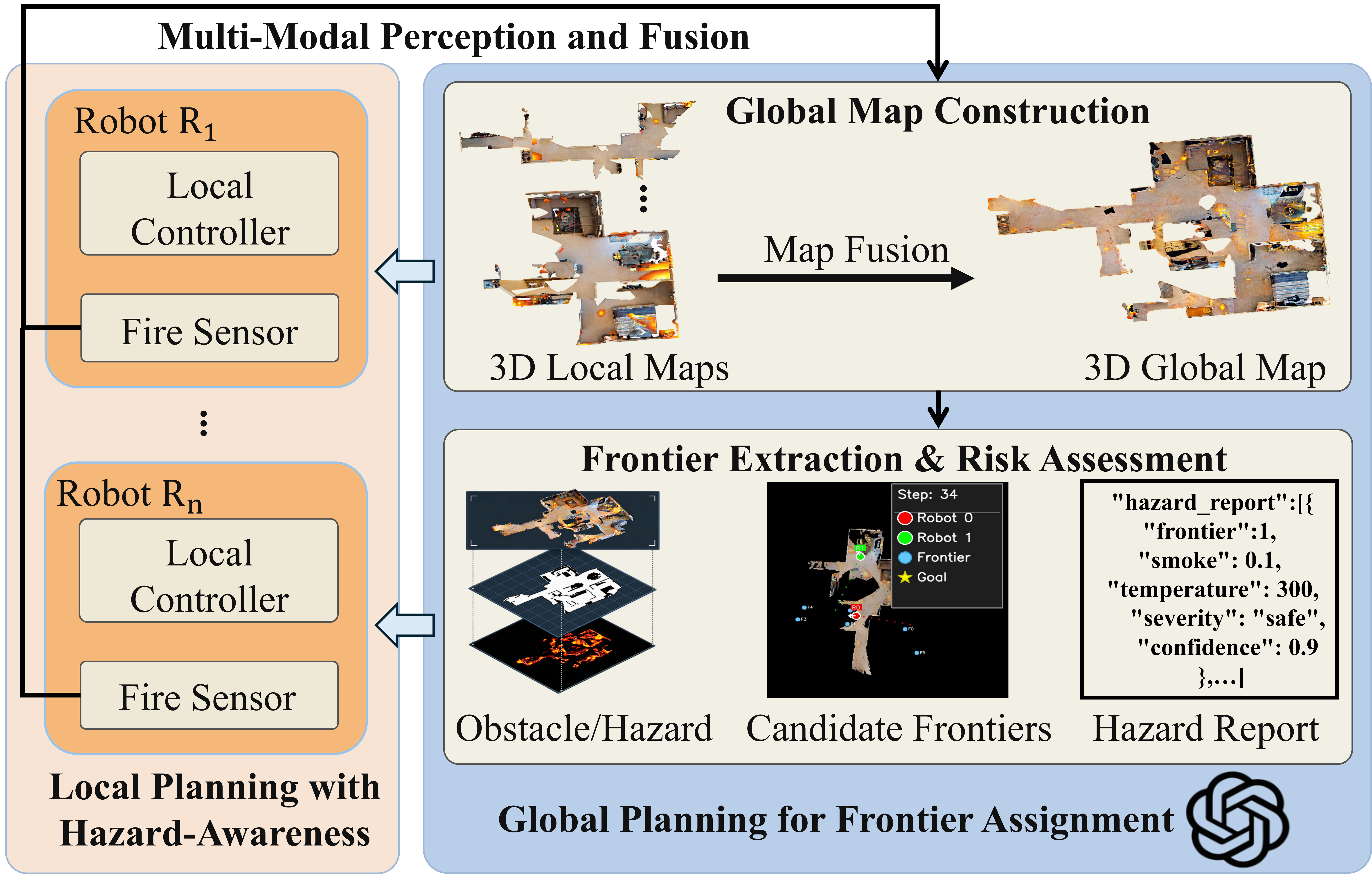}
  \vspace{-20pt}
  \caption{Overview of the unified \system framework.}
  \label{fig:System Design}
  \vspace{-15pt}
\end{figure}

As illustrated in Fig.~\ref{fig:System Design}, we propose a unified hazard-aware multi-agent navigation framework, \system, tailored for indoor fire SAR scenarios. Under this framework, each agent performs robust multi-modal perception and fusion to construct a local hazard-aware 3D representation. These local representations are aggregated into a shared global map and projected into aligned obstacle and hazard maps for frontier
extraction and risk assessment. Based on this shared representation, navigation is organized into two hierarchical stages: global frontier assignment and local path execution. The global planner determines \emph{where each robot should explore next} to enable efficient and risk-aware exploration in fire scenarios, whereas the local planner determines \emph{how each robot reaches its assigned goal}, enabling real-time generation of smooth, collision-free, and risk-sensitive trajectories. This modular formulation decouples high-level exploration decisions from low-level motion execution and allows different planning strategies to operate on a common perception and mapping backbone.

\subsection{Multi-modal Perception and Fusion}
As discussed in Appendix~\ref{app_degraded_sensing}, sensing modalities exhibit complementary behavior under fire and smoke. To maintain reliable situational awareness under such harsh conditions, our framework adopts a robust multi-modal perception pipeline that integrates RGB-D, thermal imaging, and mmWave radar signals. The goal is to (1) extract stable structural cues, (2) detect fire-related hazards, and (3) produce a unified obstacle-hazard map for downstream planning.

At each time step, the RGB, depth, and thermal images are first spatially and temporally aligned and processed by a model-agnostic fusion operator. An open-vocabulary detector and a class-agnostic segmentation model are then applied to the fused
observation to identify semantic objects and fire-related regions. Each pixel \(u\) in the fused image is back-projected
to a 3D point in the camera frame as
\(\mathbf{x}_c(u)=d(u)\mathbf{K}^{-1}\tilde{u}\),
where \(d(u)\) is the pixel depth, \(\mathbf{K}\) is
the camera intrinsic matrix, and \(\tilde{u}\) is
the homogeneous pixel coordinate.

Thermal measurements are aligned with RGB pixels to estimate temperature $T(u)$, while smoke density $S(u)$ is inferred from RGB degradation and depth consistency. Each point carries a hazard vector
\(\mathbf{h}=[T(u),S(u),\sigma(u)]\),
where \(\sigma(u)\) encodes sensing uncertainty from occlusion or smoke.

To obtain reliable geometric information under dense smoke, we leverage the smoke-penetrating capability of mmWave radar. Following prior LiDAR-supervised radar reconstruction approaches~\cite{lu2020see,prabhakara2023high}, we train a radar reconstruction model offline using synchronized mmWave--LiDAR pairs, where LiDAR provides dense geometric supervision. At runtime, the trained model requires only mmWave measurements to reconstruct a dense, LiDAR-like point cloud.
The local hazard-aware 3D point cloud is constructed by fusing vision-based semantic and hazard points with LiDAR-like geometric points reconstructed from  radar measurements. 
The local 3D point cloud maps from all robots are then transformed into a common coordinate frame and aggregated into a shared global hazard-aware 3D map. 
To mitigate spurious measurements caused by fire flickering, smoke dynamics, and thermal sensing artifacts, we apply DBSCAN~\cite{khan2014dbscan} to the merged point cloud to remove sparse outliers.

\subsection{Global Map Construction}
\label{section: Global Map Construction and Frontier Risk Assessment}
To enable efficient risk-aware exploration in fire scenarios, a global 2D obstacle–hazard map is constructed from the 3D point cloud observations collected by the robots. The map provides a compact and physically grounded representation of both structural constraints and environmental hazards.
\subsubsection{2D Obstacle-Hazard Map Construction}
At the beginning of each episode, the global 3D map $\mathcal{M}$ is projected into a 2D grid-based representation centered at the robot's initial position. The resulting map consists of two aligned channels: an obstacle map $\mathbf{O}$ and a hazard map $\mathbf{H}$.

The obstacle map is constructed via top-down projection of non-floor 3D points, where grid cells exceeding a point-density threshold are marked as occupied. This produces a binary occupancy layout used to constrain navigation. The hazard map encodes fire-related environmental risks by aggregating hazard attributes from projected 3D points. Specifically, the hazard intensity of each grid cell is computed as a weighted combination of temperature, smoke density, and sensing uncertainty:
\(\mathbf{H}(x,y)=\sum_{x_g\in(x,y)}
(w_T T+w_S S+w_\sigma \sigma)\),
where $w_T$, $w_S$, and $w_\sigma$ balance the contributions of different hazard factors. Together, $\mathbf{O}$ and $\mathbf{H}$ form a compact obstacle–risk abstraction of the fire scene.
\subsubsection{Frontier Extraction and Risk Assessment}
Frontiers are defined as the boundaries between explored and unexplored regions after removing obstacle boundaries from $\mathbf{O}$. Frontier cells are clustered via connected-component analysis, and small noisy clusters are discarded.
Each frontier is assigned a risk score by aggregating hazard intensities within its region. Let $\mathcal{F}_k$ denote the set of grid cells belonging to frontier $k$. The frontier-level risk is defined as 
\(R_k = \frac{1}{|\mathcal{F}_k|}
\sum_{(x,y)\in\mathcal{F}_k}\mathbf{H}(x,y)\).
Frontiers are then categorized into qualitative risk levels (e.g., safe, moderate, and dangerous) using predefined thresholds. Based on the resulting frontier-level risk estimates, a structured hazard report is generated to summarize the hazard attributes of all candidate frontiers. This report provides a compact textual representation of environmental risk and is used as auxiliary input for VLM-based global planning.

\subsection{Global Planning for Frontier Assignment}
\label{sec:global_planning}
After frontier extraction and risk assessment, the global
planning module determines a long-term exploration goal for each agent. Given the current robot states, global map, and frontier attributes, a global planner $\pi^G$ produces a set of
long-term goals:
\(\mathbf{g}_t^{*}=\pi^G(\mathcal{S}_t)
=\{g_1^{*},\ldots,g_N^{*}\}\),
where $\mathcal{S}_t$ summarizes the current planning state, including
the obstacle map, hazard map, robot poses, and candidate frontiers. Frontier-based planners select a goal $f_i^{*}\in\mathcal{F}_t$ for each agent $r_i$, while alternative strategies may select from other feasible map locations. We formulate global goal assignment through a common planner interface
that supports stochastic sampling, cooperative greedy
exploration~\cite{visser2013discussion}, cost--utility
optimization~\cite{julia2012comparison}, and VLM-based
planning~\cite{yu2026conavgpt,shen2025enhancing,liu2026vulcan}. All strategies operate on the same map representation, frontier information, and robot states,
enabling controlled comparison of different exploration and coordination
strategies. Hazard information is exposed through the same interface and can be incorporated by individual planners as a soft preference when selecting long-term goals. Detailed implementations of the evaluated global planners are provided in Appendix~\ref{app:global_planner}.

\subsection{Hazard-Aware Local Path Planning}
Given an assigned long-term goal, the local planning module  determines a feasible path from the current robot pose to the  target location, jointly considering geometric feasibility and environmental risk. To adapt to evolving fire hazards, the risk-aware local planner updates its trajectories at a 
higher frequency than global planning. When no accessible frontier is available, fallback goals are selected from  previously explored regions with relatively low risk. We consider two representative categories of local navigation methods:
\emph{field/search-based planners}, including FMM~\cite{sethian1996fast} and A*~\cite{hart1968formal}, which explicitly reason over spatial maps and traversal costs, and a \emph{reinforcement-learning-based planner},
PointNav DD-PPO~\cite{wijmans2020ddppo}, which directly predicts navigation actions from sensory observations. All methods are evaluated through a common local-planning interface under identical global assignments and map representations. Detailed baseline implementations of local planners
are provided in Appendix~\ref{app:local_planner}.

\section{EXPERIMENTAL EVALUATION}
\begin{figure}[t]
  \centering
  \includegraphics[width=\linewidth]{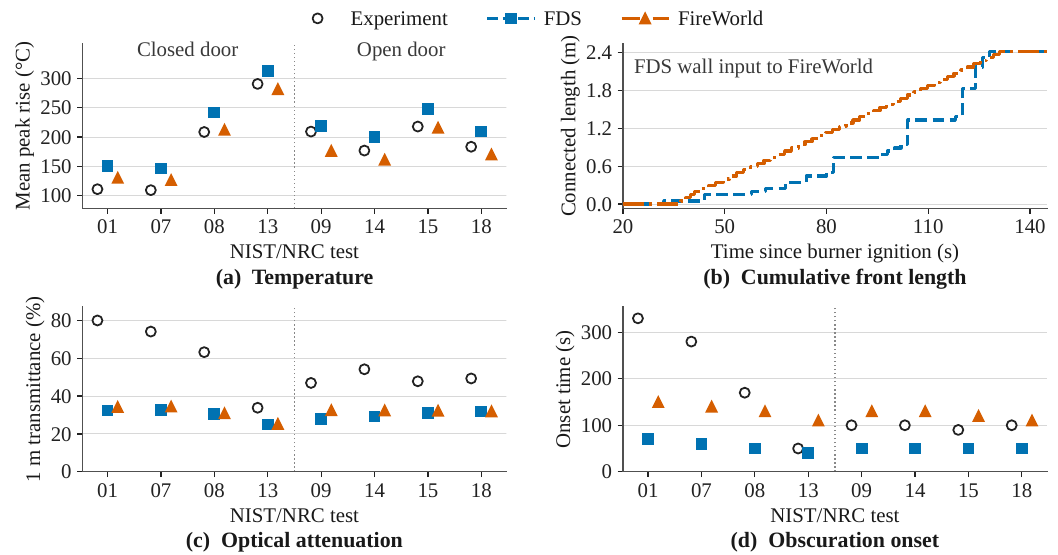}
     \caption{Physical validity assessment of \infra across (a) temperature (heat
transport), (b) cumulative material-front length (fire propagation), (c) optical attenuation, and (d) obscuration onset time, comparing with experimental measurements and high-fidelity FDS simulations.
}
  \label{fig:fireworld-physical-validity}
\end{figure}

To systematically evaluate \system, we organize our experiments
around the following seven research questions (RQs):
\textbf{RQ1 -- Physical Fidelity.}
How closely does \infra's hazard model align with experimental
measurements and high-fidelity simulation references?
\textbf{RQ2 -- Computational Efficiency.}
How quickly can \infra generate fire timelines offline and render
fire-affected observations during navigation?
\textbf{RQ3 -- Planning Effectiveness.}
How do different global and local planning strategies perform
under a common navigation framework across diverse environments?
\textbf{RQ4 -- Adaptation to Dynamic Fire.}
How effectively does \system maintain navigation performance
and safety under dynamic fire conditions?
\textbf{RQ5 -- Component Effectiveness.}
To what extent do multimodal perception and hazard-aware planning
mitigate fire-induced performance degradation?
\textbf{RQ6 -- Robustness and Generalization.}
How robust are the observed performance trends across different
scene scales, fire types and intensities, and team sizes?
\textbf{RQ7 -- Physical Feasibility.}
Can \system be deployed on physical multi-robot platforms
while maintaining practical online performance?

\vspace{-10pt}
\subsection{\infra Evaluation}
Before evaluating navigation performance, we assess the physical validity and computational efficiency of \infra to answer RQ1 and RQ2, respectively.

\subsubsection{Physical Validity Assessment}
\label{sec:physical_fidelity_eval}
To answer RQ1, we evaluate \infra across three physical dimensions: heat transport, optical attenuation, and material-front progression.
For heat transport and optical attenuation, we compare predictions from \infra
and archived NIST FDS simulations~\cite{mcgrattan2013fds,fds_nrc_output}
with corresponding measurements from eight representative
NIST/NRC compartment-fire tests~\cite{hamins2006} spanning open-
and closed-door conditions.
For material-front progression, we use a representative case
involving a PMMA panel under prescribed FDS wall
temperatures~\cite{fdsParallelPanelsOutput}.

As shown in Fig.~\ref{fig:fireworld-physical-validity},
\infra captures the measured variation in peak temperature rise
across fire conditions and produces mean optical transmittance
close to NIST FDS. Under prescribed FDS wall temperatures,
it also reaches a similar final material-front extent and
completion time. The time histories in Figs.~\ref{fig:supp_heat_traces}
and~\ref{fig:supp_smoke_traces} further show that \infra reproduces
broad temporal patterns observed in real experiments and high-fidelity
FDS, including temperature growth and decay and smoke-induced
transmittance reduction. Further experimental details are provided
in Appendix~\ref{app:physical_validity}. To
gether, these results indicate that \infra captures key thermal, optical, and conditional material-response characteristics of indoor fires, supporting its use as a physically plausible environment for navigation evaluation.



\subsubsection{Computational Efficiency}
\label{sec:computational_efficiency}
To answer RQ2, we measure the offline simulation throughput of \infra
across 36 fire timelines and the rendering latency of its two online modes.

\noindent \textbf{Baking Time of Fire Timelines.}
Fire propagation is precomputed offline and therefore does not introduce
latency into the online navigation loop. Across 36 fire timelines,
FireWorld requires 1.502 hours in total, corresponding to 150.2\,s per
timeline on average. More importantly, the baking process achieves
$3.98\times$ real-time simulation throughput, enabling dynamic fire
scenarios to be generated efficiently before evaluation, as summarized
in Table~\ref{tab:fireworld_runtime}.

\noindent \textbf{Online Rendering Time.}
We measure the rendering latency using two agents with $640\times480$
observations, excluding perception, mapping, and planning. The
\texttt{navigation\_fast} mode used in our benchmark requires only
74.85\,ms per joint observation, corresponding to 13.36 FPS.
Thus, although FireWorld introduces additional rendering computation,
it remains sufficiently fast for online embodied navigation. The
full-quality mode achieves 4.43 FPS and is mainly used for
high-fidelity visualization. Detailed runtime results are reported in
Table~\ref{tab:fireworld_runtime}. Together, these results demonstrate that \infra supports efficient
offline generation of dynamic fire scenarios while maintaining practical online rendering rates for embodied navigation evaluation.

\begin{table}[t]
    \centering
    \caption{Runtime efficiency of FireWorld. Online latency is measured
    for joint observations from two agents at $640\times480$.}
    \label{tab:fireworld_runtime}
    \small
    \begin{tabular}{lcc}
        \toprule
        \textbf{Module} & \textbf{Runtime} & \textbf{Throughput} \\
        \midrule
        Offline timeline baking
        & 150.2 s / timeline
        & $3.98\times$ real time \\
        Navigation-fast
        & 74.85 ms / observation
        & 13.36 FPS \\
        Full-quality
        & 225.73 ms / observation
        & 4.43 FPS \\
        \bottomrule
    \end{tabular}
\end{table}

\begin{figure*}[t]
    \centering
    \includegraphics[width=\textwidth]
    {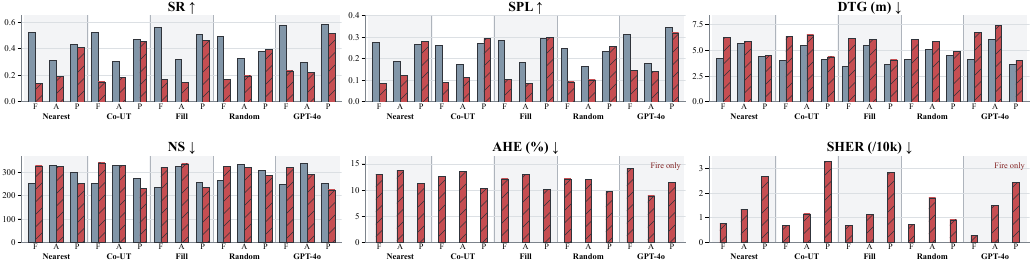}
    \vspace{-20pt}
    \caption{Conventional navigation performance under hazard-free and dynamic-fire conditions, averaged across PersonNav and ObjectNav. Gray solid and red hatched bars denote hazard-free and dynamic-fire conditions, respectively. F, A, and P denote FMM, A*, and PointNav; AHE and SHER are reported only under dynamic fire.}
    \label{fig:fire-impact-overall}
    \vspace{-10pt}
\end{figure*}

\begin{figure*}[t]
    \centering
    \includegraphics[width=\textwidth]
    {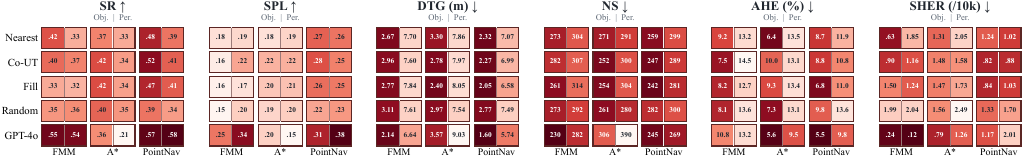}
    \vspace{-20pt}
    \caption{
    Performance heatmap of \system under dynamic fire conditions. Each cell reports ObjectNav (left) and PersonNav (right), with darker shades indicating better results.
    }
    \label{fig:fire-overall-heatmap}
    \vspace{-10pt}
\end{figure*}

\vspace{-5pt}
\subsection{Experimental Setup}
\label{sec:experimental-setup}
\textbf{Dataset Construction.}
Leveraging \infra and our category-extensible task construction pipeline (Section~\ref{category_extensible_task_construction}),
we construct the \system benchmark from 36 HM3DSem~\cite{yadav2023hm3dsem} validation scenes, comprising two complementary task subsets. For scene-native object search, we retain the standard Habitat ObjectNav episode definitions and evaluate them under the dynamic fire conditions generated by FireWorld. This subset contains 1,000 episodes spanning six representative categories: \emph{chair}, \emph{sofa}, \emph{plant}, \emph{bed}, \emph{toilet}, and \emph{TV}. To additionally evaluate search-and-rescue scenarios involving human targets, we construct a PersonNav subset, yielding 623 episodes over the same scenes while preserving the standard navigation interface and evaluation protocol.

\noindent \textbf{Setting.} 
We instantiate \system in the Habitat simulator with multiple mobile robots using Spot and Fetch embodiments. For consistent navigation and collision evaluation across embodiments, each robot is modeled with a height of \(1.41\,\mathrm{m}\) and a base radius of \(0.17\,\mathrm{m}\). Robots start from the same location with different initial orientations and share a common map. Each robot receives \(480\times640\) RGB-D observations, odometry information, simulated thermal and mmWave radar measurements, and a semantic goal category. We use YOLOv8~\cite{yolov8_ultralytics} for open-vocabulary object detection and MobileSAM~\cite{zhang2023mobilesam} for class-agnostic segmentation. Multi-robot observations are projected onto a shared \(24\times24\,\mathrm{m}\) exploration map with \(0.05\,\mathrm{m}\) resolution. For the VLM-based global planner, we use GPT-4o through the OpenAI API. Unless otherwise specified, all settings within each research objective are evaluated on 200 matched episodes, with identical perception, mapping, and episode configurations.
\vspace{-5pt}
\subsection{Evaluation Metrics}
Our evaluation considers three complementary aspects of navigation:
task performance, navigation efficiency, and safety. We report six metrics in total: Success Rate (SR), Distance to
Goal (DTG), Success weighted by Path Length (SPL), Number of Steps (NS),
Average Hazard Exposure (AHE), and Severe Hazard Exposure Rate (SHER).

\noindent \textbf{Task Performance.}
SR measures the percentage of episodes in which at least one robot successfully reaches a valid goal location. DTG measures the minimum geodesic distance between any robot and the target at episode termination, providing a measure of progress even when an episode is unsuccessful. Higher SR and lower DTG indicate better task performance.

\noindent \textbf{Navigation Efficiency.}
NS measures the steps taken before episode termination. SPL jointly considers task success and path efficiency by comparing the actual path length with the shortest path length to a valid goal location. Lower NS and higher SPL indicate more efficient navigation.

\noindent \textbf{Navigation Safety.}
AHE measures the average hazard intensity experienced across all agent-steps. SHER measures the fraction of agent-steps in which hazard intensity exceeds a predefined threshold for severe hazards. Lower AHE and SHER indicate safer navigation.


\subsection{Overall Performance}
To answer RQ3 and RQ4, we evaluate global--local planner baselines on ObjectNav and PersonNav under both hazard-free and dynamic-fire conditions (Table~\ref{tab:hazard_free_vs_fire}), and assess the full \system framework under dynamic fire (Table~\ref{tab:fire_overall}). We analyze these results from three perspectives: planning effectiveness, the impact of dynamic fire hazards, and the overall effectiveness of \system.

\noindent \textbf{Planning Effectiveness.}
As shown in Fig.~\ref{fig:fire-impact-overall}, global and local planners exhibit distinct yet complementary behavior across tasks and environmental conditions. Averaged across local planners, GPT-4o achieves the highest SR on both ObjectNav and PersonNav under both hazard-free and dynamic-fire conditions, highlighting the benefit of semantic reasoning for long-horizon exploration. The choice of local planner is likewise important, but its effectiveness depends on the environment: under hazard-free conditions, FMM achieves the highest average SR on ObjectNav (0.566) and PersonNav (0.506), whereas PointNav performs best under dynamic fire (0.410 and 0.486, respectively).
No single global--local combination dominates all metrics. Under hazard-free conditions, GPT-4o with PointNav achieves the highest PersonNav SR (0.590) and SPL (0.380), while Fill with FMM attains the highest ObjectNav SR (0.597) with the fewest steps (197.1). Across conditions, PersonNav generally exhibits lower success and longer trajectories than ObjectNav, indicating a more challenging search setting. Overall, these results highlight the complementary roles of global coordination and local execution instead of a universally optimal planner.


\noindent \textbf{Impact of Dynamic Fire Hazards.}
Fig.~\ref{fig:fire-impact-overall} compares identical planner configurations under hazard-free and dynamic-fire conditions. Averaged across both tasks and all planner combinations, dynamic fire reduces SR and SPL by 39.1\% and 31.2\%, respectively, while increasing hazard exposure. This degradation is consistent across planners, highlighting the fundamental challenge posed by evolving fire hazards.

\noindent \textbf{Performance of \system.}
Fig.~\ref{fig:fire-overall-heatmap} summarizes the performance of the \system framework. \system remains effective across both ObjectNav and PersonNav, improving average SR and SPL by 49.5\% and 31.6\%, respectively, over conventional navigation under the same fire conditions, while reducing average AHE and SHER by 13.2\% and 11.2\%. GPT-4o with PointNav achieves the highest SR (0.570 and 0.585) and SPL (0.312 and 0.377) on ObjectNav and PersonNav, respectively, whereas GPT-4o with FMM yields the lowest SHER on both tasks. Overall, these results show that \system can effectively operate under evolving fire conditions.

\begin{figure*}[t]
    \centering    \includegraphics[width=\textwidth]{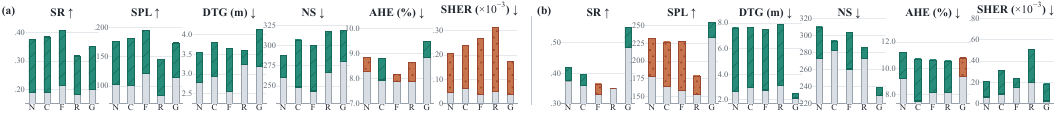}
    \vspace{-20pt}
    \caption{Ablation of multi-modal perception and fusion (a) and risk-aware planning (b). Green hatched (orange dotted) segments indicate improvements (regressions). N/C/F/R/G denote Nearest/Co-UT/Fill/Random/GPT-4o.}
    \label{fig:fire-ablation-combined}
    \vspace{-10pt}
\end{figure*}

\begin{figure*}[t]
    \centering
    \includegraphics[width=\textwidth]
    {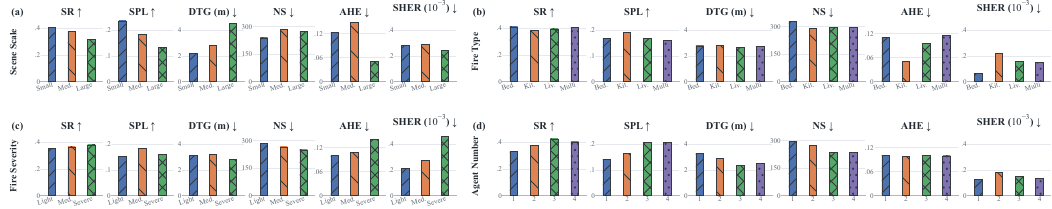}
    \vspace{-20pt}
    \caption{Sensitivity of navigation performance to scene scale, fire type,
fire severity, and team size: (a) scene scale, (b) fire type,
(c) fire severity, and (d) number of agents.}
    \label{fig:impact-factors}
    \vspace{-10pt}
\end{figure*}

\subsection{Ablation Study}
To answer RQ5, we conduct ablation studies to evaluate the contributions of perception enhancement and
risk-aware planning in \system. We use FMM as the local planner and evaluate each setting on 200 matched episodes, keeping all other components fixed.

\noindent \textbf{Multi-modal Perception and Fusion.}
We first evaluate the effect of multi-modal perception and fusion by comparing conventional RGB-D sensing with our multi-modal perception stack. As shown in Fig.~\ref{fig:fire-ablation-combined}(a), enhanced perception consistently improves task completion and navigation efficiency across all five global planners, achieving SRs of 0.318--0.408 and SPLs of 0.145--0.195, while reducing DTG to 2.557--3.231\,m and NS to 243.7--280.1 steps. Despite these performance gains, SHER increases across all five global planners, highlighting that enhanced perception alone does not ensure safer navigation. This motivates the integration of robust perception with explicit hazard-aware planning.

\begin{figure}[t]
    \centering
    \includegraphics[width=\columnwidth]{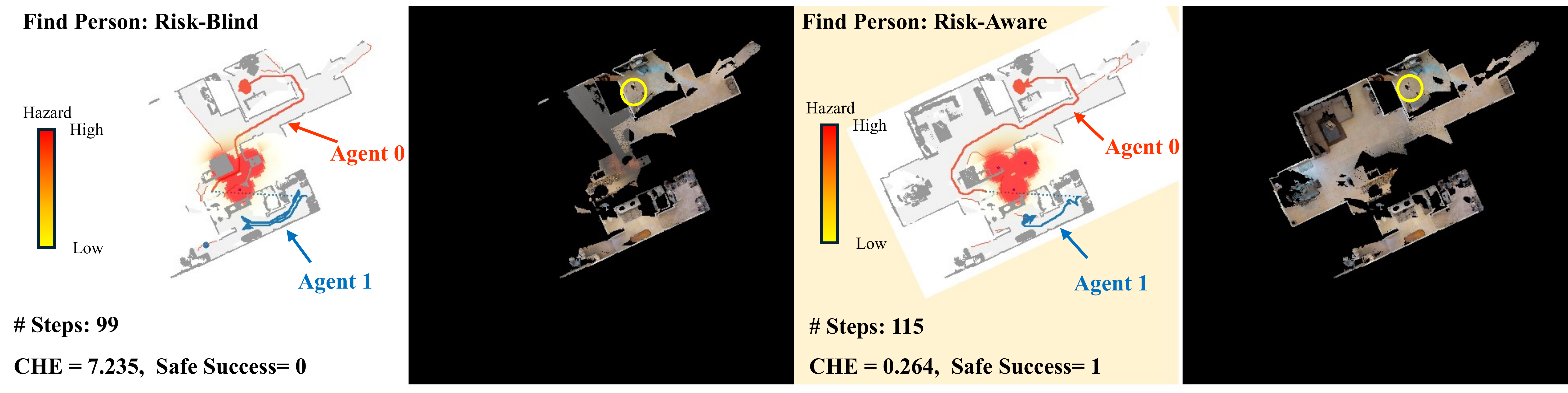}
    \vspace{-20pt}
    \caption{
    Qualitative comparison of risk-blind (left) and risk-aware
    (right) cooperative navigation under PersonNav in the same
    dynamic fire scenario.
    }
    \label{fig:risk_awareness_qualitative}
    \vspace{-10pt}
\end{figure}


\noindent \textbf{Risk Awareness.}
We next evaluate the effect of hazard-aware planning by enabling risk awareness in both global frontier assignment and local path execution. As shown in Fig.~\ref{fig:fire-ablation-combined}(b), risk-aware planning reduces SHER across all five global planners, with average AHE and SHER decreasing by 16.6\% and 63.7\%, respectively. Meanwhile, DTG decreases by 58.8\% and SR improves from 0.387 to 0.409. The decrease in SPL from 0.220 to 0.182 reflects a safety--efficiency trade-off. Notably, risk-aware GPT-4o achieves the highest SR (0.550) and SPL (0.254) and the lowest SHER ($0.0238 \times 10^{-3}$), highlighting the benefits
of combining VLM-based semantic reasoning with hazard awareness. Fig.~\ref{fig:risk_awareness_qualitative} further illustrates how risk-aware planning redirects agents toward safer routes. Overall, these results highlight the complementary roles of multi-modal perception and risk-aware planning in balancing navigation performance and hazard exposure.

\subsection{Microbenchmark Evaluation}
\label{sec:microbenchmark}
To answer RQ6, we analyze the sensitivity of navigation performance to scene scale, fire type, fire severity, and team size, as summarized in Fig.~\ref{fig:impact-factors}. In our microbenchmark experiments, we use Co-UT and FMM as the global and local planners, respectively, and vary one factor at a time while holding all others constant.

\noindent \textbf{Impact of Scene Scale.}
We divide the 36 scenes into three equal-sized groups using tertiles of their largest connected navigable area: small
($20.6$--$63.5\,\mathrm{m}^2$), medium
($64.1$--$101.0\,\mathrm{m}^2$), and large
($103.2$--$275.0\,\mathrm{m}^2$). For each group, we evaluate 200 ObjectNav episodes with medium-severity multi-origin fires. As shown in Fig.~\ref{fig:impact-factors}(a), SR and SPL decrease from 0.403 to 0.313 and from 0.237 to 0.134 as scene size increases, with large scenes requiring 15.0\% more steps. The lower AHE and SHER suggest that sparser layouts offer greater flexibility for safe rerouting and reduced hazard exposure.

\noindent \textbf{Impact of Fire Type.}
Fig.~\ref{fig:impact-factors}(b) compares four fire types at medium severity. SR remains similar across settings (0.385--0.410), while multi-origin fires yield the lowest SPL (0.161) and highest AHE (0.115), suggesting that spatially complex fires may increase navigation cost and hazard exposure. Overall, fire type has limited impact on task completion but may notably influence navigation efficiency and safety.

\noindent \textbf{Impact of Fire Severity.}
Fig.~\ref{fig:impact-factors}(c) compares light, medium, and severe multi-origin fires across the same set of scenes. SR remains relatively stable (0.355--0.380), whereas AHE increases from 0.100 to 0.141 and SHER from $0.209\times10^{-3}$ to $0.460\times10^{-3}$. These results indicate that higher fire severity primarily increases the navigation risks, while task performance and navigation efficiency remain relatively stable.

\noindent \textbf{Impact of Agent Number.}
As shown in Fig.~\ref{fig:impact-factors}(d), increasing the team size generally improves navigation performance and efficiency through parallel exploration. Averaged across global planners, SR increases from 33.00\% with one agent to 42.50\% with three agents, while SPL rises from 0.142 to 0.207 and NS decreases from 296.8 to 237.3. However, adding more agents yields little further benefit, with SR decreasing slightly to 40.25\% and SPL and NS remaining nearly unchanged. These results demonstrate clear multi-agent gains but also diminishing returns as team size increases.

\begin{table*}[t]
    \centering
    \caption{
    Runtime breakdown of the online navigation pipeline.
    Values are reported as the mean and standard deviation over 100 runs.
    VLM planning is invoked only during global replanning.
    }
    \label{tab:runtime}
    \fontsize{9}{10}\selectfont
    \setlength{\tabcolsep}{2mm}
    \renewcommand{\arraystretch}{1.25}

    \begin{tabular}{lccccccc}
        \toprule
        \textbf{Statistic} &
        \multicolumn{7}{c}{\textbf{Runtime (ms)}} \\
        \cmidrule(lr){2-8}
        &
        \textbf{Preprocessing} &
        \textbf{Mapping} &
        \shortstack{\textbf{Exploration}\\\textbf{Planning}} &
        \shortstack{\textbf{VLM}\\\textbf{Planning}} &
        \textbf{Visualization} &
        \textbf{Communication} &
        \shortstack{\textbf{Action}\\\textbf{Completion}} \\
        \midrule

        Mean
        & 57.0
        & 89.63
        & 100.1
        & 2155.4
        & 33.7
        & 4.31
        & 378.4 \\

        Std.
        & 32.6
        & 34.16
        & 15.9
        & 578.6
        & 12.1
        & 13.83
        & 112.43 \\

        \bottomrule
    \end{tabular}
    \vspace{-6pt}
\end{table*}

\subsection{Physical Experiments}
\label{sec:physical_experiments}
To answer RQ7, we deploy our framework on two Unitree Go2 quadruped robots, 
each equipped with an Intel RealSense D455 RGB-D camera and 
a Livox Mid-360 LiDAR, as shown in Fig.~\ref{fig:robots}. 
We evaluate cooperative search on these robots and measure the runtime of each navigation module.

\begin{figure}[t]
    \centering

    \includegraphics[width=8.5cm]{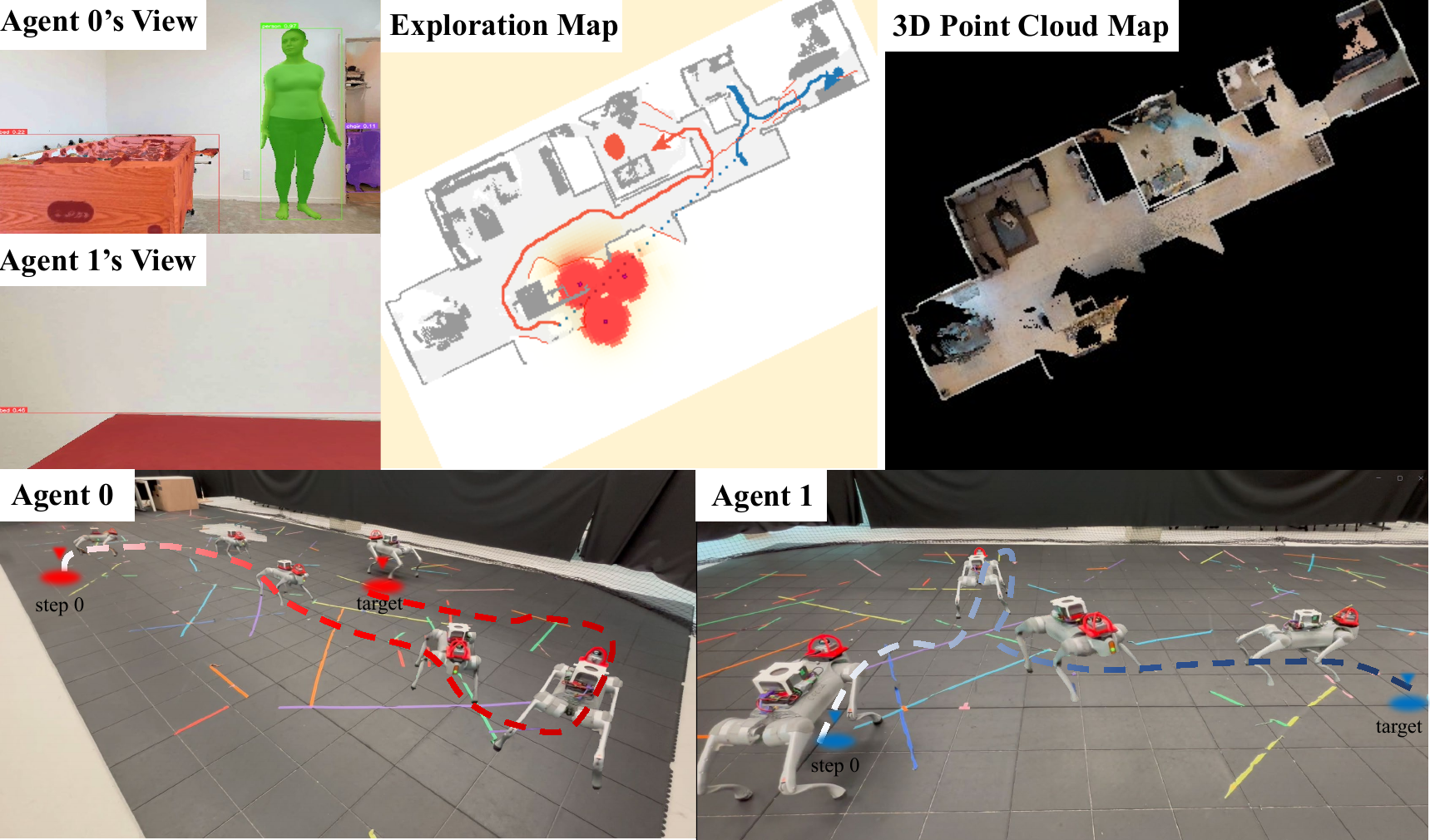}
    \vspace{-20pt}
  \caption{ Real-world robot navigation to find a person.}
  \label{fig:real_world_navigation_person}
  \vspace{-10pt}
\end{figure}

\noindent \textbf{Sim-to-real deployment.}
\infra generates fire hazards and multi-modal observations, which are fed into the deployed navigation framework for reasoning and action planning. The onboard LiDAR, 
IMU, and RGB-D sensors are only used for localization and 
trajectory tracking. Specifically, 
FAST-LIO2~\cite{fastlio2} estimates each robot's pose using 
LiDAR and IMU measurements, which is continuously synchronized 
with its simulated counterpart. Based on the shared map and 
robot poses, the framework generates navigation actions and 
corresponding motion trajectories, which are then executed 
by the physical robots. This setup preserves the perception and planning pipeline used in simulation while closing the control loop through physical robot motion and pose feedback. Fig.~\ref{fig:real_world_navigation_person} and Fig.~\ref{fig:real_world_navigation_bed} illustrate two representative real-robot deployments 
in which two quadruped robots cooperatively search for a person and a bed under simulated fire hazards.

\noindent \textbf{Online Navigation Pipeline.}
All perception and high-level planning modules run on a 
workstation with an NVIDIA RTX 4060 Ti GPU, while localization, 
trajectory tracking, and low-level control run onboard at 
approximately 10\,Hz. Table~\ref{tab:runtime} reports the mean 
and standard deviation of runtime over 100 executions of each 
module. The navigation loop operates at approximately 4\,Hz 
on our platform. VLM-based global planning incurs an average latency of 
2.1\,s but is invoked only at global replanning intervals 
(every 25 navigation steps in our setting), allowing local planning to continue between global planning updates. These results demonstrate the practical feasibility of deploying 
FireNav for closed-loop cooperative navigation on physical 
robots.

\section{DISCUSSION \& LIMITATION}
\noindent\textbf{Backbone for dynamic embodied tasks.}
The design of \system is not tied to a specific simulator or navigation dataset. The same pipeline can be adapted to other simulators and datasets with compatible scene representations. This makes \system a potential backbone for studying embodied agents and tasks in complex, dynamic environments beyond fire navigation.

\noindent\textbf{Physical fidelity and scalability.}
\infra balances physical fidelity and computational efficiency for embodied navigation. It captures key fire characteristics without requiring CFD-level simulation. By decoupling hazard propagation from online robot control, \infra enables scalable environment generation and low-latency interaction.

\noindent\textbf{Safety and efficiency trade-off.}
Navigation in dynamic fire environments requires balancing safety and efficiency, as avoiding hazards may introduce longer detours or delay exploration. \system incorporates risk as a soft planning cost to balance navigation progress against hazard exposure. Future work could adapt this trade-off to hazard severity, mission urgency, and the remaining navigation budget.

\noindent\textbf{Toward predictive hazard-aware navigation.}
The current framework reacts to estimated hazards without anticipating their evolution. \infra's time-varying hazard representation provides a foundation for predictive planning that jointly considers travel time and future hazards.

\noindent\textbf{Limitations and future work.}
\system employs a lightweight physics model rather than full CFD and does not capture all fire phenomena. High-fidelity sensor synthesis is beyond the scope of this work, but our modular design allows the integration of higher-fidelity sensor models. Hazard evolution is currently precomputed and thus unaffected by robot actions. Our multi-agent evaluation also assumes reliable shared communication. Future work will incorporate calibrated sensor models, communication-constrained coordination, bidirectional environment interaction, and larger-scale real-world evaluation.

\section{RELATED WORK}
\noindent \textbf{Benchmarks for Embodied Navigation.}
Embodied navigation benchmarks such as Habitat and HM3D provide realistic 3D environments and standardized interfaces for tasks including PointNav and ObjectNav~\cite{savva2019habitat,ramakrishnan2021hm3d}. Recent benchmarks further extend embodied navigation toward open-vocabulary and lifelong goals~\cite{yokoyama2024ovon,khanna2024goatbench}, interactive tasks~\cite{xia2020interactive}, disaster response~\cite{zhou2024hazard}, and multi-agent navigation~\cite{chen2025emos,wang2026conavbench,lin2026sentinel}. However, existing benchmarks do not jointly support physics-grounded evolving hazards, cooperative multi-agent navigation, and extensible goals; \system unifies these capabilities within a common benchmark.

\noindent \textbf{Multi-agent Cooperative Navigation.}
Prior multi-agent navigation studies have investigated coordinated exploration and communication-aware collaboration~\cite{burgard2005coordinated,visser2013discussion}, while learning based methods further improve cooperative visual exploration and task allocation~\cite{yu2022maans}. Recent approaches leverage VLMs for semantic reasoning and coordinated goal assignment~\cite{shen2025enhancing,yu2026conavgpt}, with emerging efforts extending multi-agent navigation toward fire-disaster response and dynamic threats~\cite{liu2026vulcan,lin2026sentinel}. However, cooperative navigation under evolving hazards remains underexplored; \system addresses this gap with unified hazard-aware multi-agent perception and planning.

\noindent \textbf{Search and Rescue (SAR).}
Robotic SAR has been widely studied across aerial, ground, and marine platforms~\cite{delmerico2019rescue,lyu2023uav}, with multi-robot systems enabling cooperative search and situational awareness~\cite{queralta2020sar}. Prior simulation studies range from abstract disaster-response platforms~\cite{tadkoro2000robocup} and handcrafted robotic scenarios~\cite{shree2021exploiting} to recent dynamic embodied environments~\cite{zhou2024hazard}. \system complements these efforts with scalable cooperative SAR under physics-grounded evolving indoor fire, jointly modeling hazard dynamics, degraded multimodal sensing, and multi-agent navigation.

\section{CONCLUSION}
We present \system, the first physics-based and scalable benchmark for cooperative multi-agent navigation in dynamic indoor fire environments. Its underlying infrastructure, \infra, automatically transforms static 3D scenes into configurable and reproducible fire environments, balancing physical fidelity and computational efficiency while supporting hazard-coupled sensing and category-extensible task construction. Building on this infrastructure, \system provides a unified framework for multimodal perception, cooperative planning, and risk-aware navigation. Extensive evaluations across ObjectNav and PersonNav, diverse planners, scenes, fire conditions and team sizes demonstrate that dynamic hazards substantially challenge conventional navigation, while \system adapts effectively to such environments through multimodal perception and hazard-aware planning, enhancing both robustness and safety. 
We hope \system serves as a reusable foundation for developing and evaluating embodied intelligence in complex, dynamic, and hazardous environments beyond fire navigation.

\bibliographystyle{ACM-Reference-Format}
\bibliography{references}

@article{Grundy2025TaiPoFire,
  author = {Grundy, Tom},
  title = {Tai Po fire: What we know about Hong Kong’s deadliest fire in decades},
  journal = {Hong Kong Free Press},
  year = {2025},
  month = {Nov},
  day = {29},
  url = {https://hongkongfp.com/2025/11/29/tai-po-fire-what-we-know-about-hong-kongs-deadliest-fire-in-decades/},
  note         = {Accessed: 2025-12-29}
}

@software{yolov8_ultralytics,
  author = {Glenn Jocher and Ayush Chaurasia and Jing Qiu},
  title = {Ultralytics YOLOv8},
  version = {8.0.0},
  year = {2023},
  url = {https://github.com/ultralytics/ultralytics},
  orcid = {0000-0001-5950-6979, 0000-0002-7603-6750, 0000-0003-3783-7069},
  license = {AGPL-3.0}
}

@ARTICLE{fastlio2,
  author={Xu, Wei and Cai, Yixi and He, Dongjiao and Lin, Jiarong and Zhang, Fu},
  journal={IEEE Transactions on Robotics}, 
  title={FAST-LIO2: Fast Direct LiDAR-Inertial Odometry}, 
  year={2022},
  volume={38},
  number={4},
  pages={2053-2073},
  doi={10.1109/TRO.2022.3141876}}

@ARTICLE{yu2026conavgpt,
  author={Yu, Bangguo and Yuan, Qihao and Li, Kailai and Kasaei, Hamidreza and Cao, Ming},
  journal={IEEE Robotics and Automation Letters}, 
  title={Co-NavGPT: Multirobot Cooperative Visual Semantic Navigation Using Vision Language Models}, 
  year={2026},
  volume={11},
  number={2},
  pages={2122-2129},
  doi={10.1109/LRA.2025.3645650}}

@inproceedings{shen2025enhancing,
  title={Enhancing multi-robot semantic navigation through multimodal chain-of-thought score collaboration},
  author={Shen, Zhixuan and Luo, Haonan and Chen, Kexun and Lv, Fengmao and Li, Tianrui},
  booktitle={Proceedings of the AAAI Conference on Artificial Intelligence},
  volume={39},
  number={14},
  pages={14664--14672},
  year={2025}
}

@inproceedings{savva2019habitat,
  title={Habitat: A platform for embodied ai research},
  author={Savva, Manolis and Kadian, Abhishek and Maksymets, Oleksandr and Zhao, Yili and Wijmans, Erik and Jain, Bhavana and Straub, Julian and Liu, Jia and Koltun, Vladlen and Malik, Jitendra and others},
  booktitle={Proceedings of the IEEE/CVF international conference on computer vision},
  pages={9339--9347},
  year={2019}
}

@inproceedings{visser2013discussion,
  title={Discussion of multi-robot exploration in communication-limited environments},
  author={Visser, Arnoud and De Hoog, Julian and Jim{\'e}nez-Gonz{\'a}lez, Adrian and de-Dios, J-R Martinez},
  booktitle={Workshop” Towards Fully Decentralized Multi-Robot Systems: Hardware, Software and Integration” at the ICRA Conference},
  year={2013}
}

@article{julia2012comparison,
  title={A comparison of path planning strategies for autonomous exploration and mapping of unknown environments},
  author={Juli{\'a}, Miguel and Gil, Arturo and Reinoso, Oscar},
  journal={Autonomous Robots},
  volume={33},
  number={4},
  pages={427--444},
  year={2012},
  publisher={Springer}
}

@article{wagner2026fire,
  title={Fire as a Service: Augmenting Robot Simulators with Thermally and Visually Accurate Fire Dynamics},
  author={Wagner, Anton R and Rao, Madhan Balaji and Wrede, Helge and Pirk, S{\"o}ren and Xiao, Xuesu},
  journal={arXiv preprint arXiv:2603.19063},
  year={2026}
}

@inproceedings{ramakrishnan2021hm3d,
 author = {Ramakrishnan, Santhosh Kumar and Gokaslan, Aaron and Wijmans, Erik and Maksymets, Oleksandr and Clegg, Alexander and Turner, John and Undersander, Eric and Galuba, Wojciech and Westbury, Andrew and Chang, Angel and Savva, Manolis and Zhao, Yili and Batra, Dhruv},
 booktitle = {Proceedings of the Neural Information Processing Systems Track on Datasets and Benchmarks},
 editor = {J. Vanschoren and S. Yeung},
 pages = {},
 title = {Habitat-Matterport 3D Dataset (HM3D): 1000 Large-scale 3D Environments for Embodied AI},
 url = {https://datasets-benchmarks-proceedings.neurips.cc/paper_files/paper/2021/file/34173cb38f07f89ddbebc2ac9128303f-Paper-round2.pdf},
 volume = {1},
 year = {2021}
}

@InProceedings{yadav2023hm3dsem,
    author    = {Yadav, Karmesh and Ramrakhya, Ram and Ramakrishnan, Santhosh Kumar and Gervet, Theo and Turner, John and Gokaslan, Aaron and Maestre, Noah and Chang, Angel Xuan and Batra, Dhruv and Savva, Manolis and Clegg, Alexander William and Chaplot, Devendra Singh},
    title     = {Habitat-Matterport 3D Semantics Dataset},
    booktitle = {Proceedings of the IEEE/CVF Conference on Computer Vision and Pattern Recognition (CVPR)},
    month     = {June},
    year      = {2023},
    pages     = {4927-4936}
}

@inproceedings{yokoyama2024ovon,
  title     = {{HM3D-OVON}: A Dataset and Benchmark for Open-Vocabulary
               Object Goal Navigation},
  author    = {Yokoyama, Naoki and Ramrakhya, Ram and Das, Abhishek
               and Batra, Dhruv and Ha, Sehoon},
  booktitle = {2024 IEEE/RSJ International Conference on Intelligent
               Robots and Systems (IROS)},
  pages     = {5543--5550},
  year      = {2024},
  doi       = {10.1109/IROS58592.2024.10802709}
}

@techreport{mcgrattan2013fds,
  title       = {Fire Dynamics Simulator Technical Reference Guide,
                 Volume 1: Mathematical Model},
  author      = {McGrattan, Kevin B. and McDermott, Randall
                 and Weinschenk, Craig and Overholt, Kristopher
                 and Hostikka, Simo and Floyd, Jason},
  institution = {National Institute of Standards and Technology},
  number      = {NIST SP 1018-6},
  address     = {Gaithersburg, MD},
  year        = {2013},
  doi         = {10.6028/NIST.SP.1018e6}
}

@inproceedings{zhou2024hazard,
  title={Hazard challenge: Embodied decision making in dynamically changing environments},
  author={Zhou, Qinhong and Chen, Sunli and Wang, Yisong and Xu, Haozhe and Du, Weihua and Zhang, Hongxin and Du, Yilun and Tenenbaum, Joshua B and Gan, Chuang},
  booktitle={International Conference on Learning Representations},
  volume={2024},
  pages={50097--50113},
  year={2024}
}

@article{starr2014sensors,
  title   = {Evaluation of Navigation Sensors in Fire Smoke Environments},
  author  = {Starr, Joseph W. and Lattimer, Brian Y.},
  journal = {Fire Technology},
  volume  = {50},
  number  = {6},
  pages   = {1459--1481},
  year    = {2014},
  doi     = {10.1007/s10694-013-0356-3}
}

@article{kim2015firefighting,
  title   = {Firefighting Robot Stereo Infrared Vision and Radar Sensor
             Fusion for Imaging Through Smoke},
  author  = {Kim, Jong-Hwan and Starr, Joseph W. and Lattimer, Brian Y.},
  journal = {Fire Technology},
  volume  = {51},
  number  = {4},
  pages   = {823--845},
  year    = {2015},
  doi     = {10.1007/s10694-014-0413-6}
}

@inproceedings{lamorlette2002structural,
  title={Structural modeling of flames for a production environment},
  author={Lamorlette, Arnauld and Foster, Nick},
  booktitle={Proceedings of the 29th annual conference on Computer graphics and interactive techniques},
  pages={729--735},
  year={2002}
}

@inproceedings{nguyen2002physically,
  title={Physically based modeling and animation of fire},
  author={Nguyen, Duc Quang and Fedkiw, Ronald and Jensen, Henrik Wann},
  booktitle={Proceedings of the 29th annual conference on Computer graphics and interactive techniques},
  pages={721--728},
  year={2002}
}

@inproceedings{liu2026vulcan,
  author    = {Shengding Liu and Qiben Yan},
  title     = {{VULCAN}: Vision-Language-Model Enhanced Multi-Agent
               Cooperative Navigation for Indoor Fire-Disaster Response},
  booktitle = {IEEE INFOCOM 2026 Workshop on Embodied Intelligence Networks (EIN)},
  year      = {2026}
}

@article{burgard2005coordinated,
  title={Coordinated multi-robot exploration},
  author={Burgard, Wolfram and Moors, Mark and Stachniss, Cyrill and Schneider, Frank E},
  journal={IEEE Transactions on robotics},
  volume={21},
  number={3},
  pages={376--386},
  year={2005},
  publisher={IEEE}
}

@inproceedings{yu2022maans,
  title     = {Learning Efficient Multi-Agent Cooperative Visual Exploration},
  author    = {Yu, Chao and Yang, Xinyi and Gao, Jiaxuan
               and Yang, Huazhong and Wang, Yu and Wu, Yi},
  booktitle = {European Conference on Computer Vision (ECCV)},
  pages     = {497--515},
  year      = {2022},
  doi       = {10.1007/978-3-031-19842-7_29}
}

@article{sethian1996fast,
  title={A fast marching level set method for monotonically advancing fronts.},
  author={Sethian, James A},
  journal={proceedings of the National Academy of Sciences},
  volume={93},
  number={4},
  pages={1591--1595},
  year={1996}
}

@article{hart1968formal,
  author  = {Hart, Peter E. and Nilsson, Nils J. and Raphael, Bertram},
  title   = {A Formal Basis for the Heuristic Determination of Minimum Cost Paths},
  journal = {IEEE Transactions on Systems Science and Cybernetics},
  volume  = {4},
  number  = {2},
  pages   = {100--107},
  year    = {1968}
}

@inproceedings{wijmans2020ddppo,
  author    = {Wijmans, Erik and Kadian, Abhishek and Morcos, Ari and
               Lee, Stefan and Essa, Irfan and Parikh, Devi and
               Savva, Manolis and Batra, Dhruv},
  title     = {{DD-PPO}: Learning Near-Perfect PointGoal Navigators
               from 2.5 Billion Frames},
  booktitle = {International Conference on Learning Representations (ICLR)},
  year      = {2020}
}

@inproceedings{wang2026conavbench,
  title={Conavbench: Collaborative long-horizon vision-language navigation benchmark},
  author={Wang, Tianhang and Li, Xinhai and Lu, Fan and Gong, Tianshi and Dong, Jiankun and Xue, Weiyi and Qu, Sanqing and Bai, Chenjia and Chen, Guang},
  booktitle={The Fourteenth International Conference on Learning Representations},
  year={2026}
}

@article{xia2020interactive,
  author  = {Xia, Fei and Shen, William B. and Li, Chengshu and
             Kasimbeg, Priya and Tchapmi, Micael Edmond and Toshev, Alexander
             and Martin-Martin, Roberto and Savarese, Silvio},
  title   = {Interactive Gibson Benchmark: A Benchmark for Interactive
             Navigation in Cluttered Environments},
  journal = {IEEE Robotics and Automation Letters},
  volume  = {5},
  number  = {2},
  pages   = {713--720},
  year    = {2020}
}

@inproceedings{wani2020multion,
  author    = {Wani, Saim and Patel, Shivansh and Jain, Unnat and
               Chang, Angel X. and Savva, Manolis},
  title     = {MultiON: Benchmarking Semantic Map Memory Using
               Multi-Object Navigation},
  booktitle = {Advances in Neural Information Processing Systems},
  volume    = {33},
  year      = {2020}
}

@inproceedings{khanna2024goatbench,
  author    = {Khanna, Mukul and Ramrakhya, Ram and Chhablani, Gunjan
               and Yenamandra, Sriram and Gervet, Theophile and Chang, Matthew
               and Kira, Zsolt and Chaplot, Devendra Singh and Batra, Dhruv
               and Mottaghi, Roozbeh},
  title     = {GOAT-Bench: A Benchmark for Multi-Modal Lifelong Navigation},
  booktitle = {Proceedings of the IEEE/CVF Conference on Computer Vision
               and Pattern Recognition},
  pages     = {16373--16383},
  year      = {2024}
}

@inproceedings{chen2025emos,
  author    = {Chen, Junting and Yu, Checheng and Zhou, Xunzhe and Xu, Tianqi
               and Mu, Yao and Hu, Mengkang and Shao, Wenqi and Wang, Yikai
               and Li, Guohao and Shao, Lin},
  title     = {EMOS: Embodiment-Aware Heterogeneous Multi-Robot Operating
               System with LLM Agents},
  booktitle = {International Conference on Learning Representations},
  year      = {2025}
}

@article{wu2026navverse,
  author  = {Wu, Junzhe and Hu, Yue and Han, Zeyu and Chang, Po-Hsun
             and Dong, Yinan and Rabiei, Behrad and Ghaffari, Maani},
  title   = {NavVerse: Benchmarking Indoor-to-Outdoor Embodied Navigation
             in Continuous Robot Simulation},
  journal = {arXiv preprint arXiv:2607.19695},
  year    = {2026}
}

@article{lin2026sentinel,
  author  = {Lin, Xiangye and Zhang, Hongxin and Deng, Ruxi
             and Zhou, Qinhong and Gan, Chuang},
  title   = {Sentinel: Embodied Cooperative Spatial Reasoning and Planning},
  journal = {arXiv preprint arXiv:2605.26239},
  year    = {2026}
}

@inproceedings{lu2020see,
  title={See through smoke: robust indoor mapping with low-cost mmwave radar},
  author={Lu, Chris Xiaoxuan and Rosa, Stefano and Zhao, Peijun and Wang, Bing and Chen, Changhao and Stankovic, John A and Trigoni, Niki and Markham, Andrew},
  booktitle={Proceedings of the 18th International Conference on Mobile Systems, Applications, and Services},
  pages={14--27},
  year={2020}
}

@inproceedings{prabhakara2023high,
  title={High resolution point clouds from mmwave radar},
  author={Prabhakara, Akarsh and Jin, Tao and Das, Arnav and Bhatt, Gantavya and Kumari, Lilly and Soltanaghai, Elahe and Bilmes, Jeff and Kumar, Swarun and Rowe, Anthony},
  booktitle={2023 IEEE International Conference on Robotics and Automation (ICRA)},
  pages={4135--4142},
  year={2023},
  organization={IEEE}
}

@article{max1995optical,
  author  = {Max, Nelson},
  title   = {Optical Models for Direct Volume Rendering},
  journal = {IEEE Transactions on Visualization and Computer Graphics},
  volume  = {1},
  number  = {2},
  pages   = {99--108},
  year    = {1995},
  doi     = {10.1109/2945.468400}
}

@article{delmerico2019rescue,
  title={The current state and future outlook of rescue robotics},
  author={Delmerico, Jeffrey and Mintchev, Stefano and Giusti, Alessandro and Gromov, Boris and Melo, Kamilo and Horvat, Tomislav and Cadena, Cesar and Hutter, Marco and Ijspeert, Auke and Floreano, Dario and others},
  journal={Journal of Field Robotics},
  volume={36},
  number={7},
  pages={1171--1191},
  year={2019},
  publisher={Wiley Online Library}
}

@article{lyu2023uav,
  title={Unmanned aerial vehicles for search and rescue: A survey},
  author={Lyu, Mingyang and Zhao, Yibo and Huang, Chao and Huang, Hailong},
  journal={Remote Sensing},
  volume={15},
  number={13},
  pages={3266},
  year={2023},
  publisher={MDPI}
}

@article{queralta2020sar,
  title={Collaborative multi-robot search and rescue: Planning, coordination, perception, and active vision},
  author={Queralta, Jorge Pena and Taipalmaa, Jussi and Pullinen, Bilge Can and Sarker, Victor Kathan and Gia, Tuan Nguyen and Tenhunen, Hannu and Gabbouj, Moncef and Raitoharju, Jenni and Westerlund, Tomi},
  journal={IEEE access},
  volume={8},
  pages={191617--191643},
  year={2020},
  publisher={IEEE}
}

@article{shree2021exploiting,
  title={Exploiting natural language for efficient risk-aware multi-robot sar planning},
  author={Shree, Vikram and Asfora, Beatriz and Zheng, Rachel and Hong, Samantha and Banfi, Jacopo and Campbell, Mark},
  journal={IEEE Robotics and Automation Letters},
  volume={6},
  number={2},
  pages={3152--3159},
  year={2021},
  publisher={IEEE}
}

@inproceedings{tadkoro2000robocup,
  title={The robocup-rescue: An it challenge to emergency response problem in disaster},
  author={Tadkoro, S and Kitano, H and Takahashi, T and Noda, I and Matsubara, H and Shinjoh, A and Koto, T and Takeuchi, I and Takahashi, H and Matsuno, F and others},
  booktitle={2000 26th Annual Conference of the IEEE Industrial Electronics Society. IECON 2000. 2000 IEEE International Conference on Industrial Electronics, Control and Instrumentation. 21st Century Technologies},
  volume={1},
  pages={126--131},
  year={2000},
  organization={IEEE}
}

@inproceedings{khan2014dbscan,
  title={DBSCAN: Past, present and future},
  author={Khan, Kamran and Rehman, Saif Ur and Aziz, Kamran and Fong, Simon and Sarasvady, Sababady},
  booktitle={The fifth international conference on the applications of digital information and web technologies (ICADIWT 2014)},
  pages={232--238},
  year={2014},
  organization={IEEE}
}

@techreport{hamins2006,
  author      = {Hamins, A. and Maranghides, A. and Johnsson, R. and
                 Donnelly, M. and Yang, J. and Mulholland, G. and
                 Anleitner, R. L.},
  title       = {Report of Experimental Results for the International
                 Fire Model Benchmarking and Validation Exercise {\#3}},
  institution = {National Institute of Standards and Technology},
  type        = {Special Publication},
  number      = {1013-1},
  year        = {2006},
  note        = {Also published as NUREG/CR-6905},
  doi         = {10.6028/NIST.SP.1013-1}
}

@article{zhang2023mobilesam,
  title={Faster Segment Anything: Towards Lightweight
         SAM for Mobile Applications},
  author={Zhang, Chaoning and Han, Dongshen and Qiao, Yu
          and Kim, Jung Uk and Bae, Sung-Ho
          and Lee, Seungkyu and Hong, Choong Seon},
  journal={arXiv preprint arXiv:2306.14289},
  year={2023}
}

@misc{fds_nrc_output,
  author = {{Fire Dynamics Simulator Development Team}},
  title  = {{FDS} Model Validation Output:
            {NIST/NRC} Compartment Fire Tests},
  year   = {[n.\,d.]},
  url    = {https://github.com/firemodels/out/tree/master/NIST_NRC},
  note   = {GitHub repository},
  lastaccessed = {December 7, 2026}
}

@misc{faaCargoExpData,
  author = {{Fire Dynamics Simulator Development Team}},
  title  = {{FAA} Cargo Compartments: Experimental Data},
  year   = {[n.\,d.]},
  url    = {https://github.com/firemodels/exp/tree/master/FAA_Cargo_Compartments},
  note   = {Fire Research Division Experimental Database},
  lastaccessed = {December 7, 2026}
}

@misc{fdsParallelPanelsOutput,
  author = {{Fire Dynamics Simulator Development Team}},
  title  = {{FDS} Model Validation Output:
            {NIST/NRC} Parallel Panels},
  year   = {[n.\,d.]},
  url    = {https://github.com/firemodels/out/tree/master/NIST_NRC_Parallel_Panels},
  note   = {GitHub repository},
  lastaccessed = {December 7, 2026}
}

@String{Computing = "Computing" }

@String{Computer = "{IEEE} Computer" }

@String{Springer = "Springer-Verlag" }

@ArtifactSoftware{R,
    title = {R: A Language and Environment for Statistical Computing},
    author = {{R Core Team}},
    organization = {R Foundation for Statistical Computing},
    address = {Vienna, Austria},
    year = {2019},
    url = {https://www.R-project.org/},
}

\appendix

\section{Dynamic Fire Scenario Construction}
\label{app_fire_world}

\subsection{Trial and Error}
\label{app_trial_and_error}
Our initial approach to constructing dynamic fire environments was to directly modify the underlying scene assets. Specifically, we edited the
original \texttt{.glb} scene files in Blender and augmented them with fire- and smoke-related visual effects. Semi-transparent textured
billboards were used to approximate smoke, while animation was applied to produce time-varying smoke motion. This approach can generate
visually realistic dynamic fire scenes in a general-purpose rendering environment and, at first glance, provides a straightforward way to
convert an existing indoor scene into a fire-affected environment.

We subsequently attempted to import these modified assets into both Habitat and Isaac Sim. In practice, however, this asset-level approach
proved difficult to integrate reliably with embodied-navigation simulators. Their rendering pipelines are primarily designed for efficient robotic perception, interaction, and physics simulation, rather than for faithfully reproducing arbitrary animated transparency
and complex time-varying visual effects authored in external graphics tools. As a result, transparency, animated smoke layers, and related
effects were not consistently preserved after import, making direct patching of the scene \texttt{.glb} files unsuitable for our benchmark
construction pipeline.

More importantly, even if such visual effects could be reproduced faithfully, asset-level animation would provide only a visually plausible approximation of fire. The appearance of flames and smoke would remain largely decoupled from physically meaningful quantities such as temperature, fuel availability, smoke density, and spatial hazard propagation. This limitation motivated us to move away from purely asset-based scene editing and instead represent fire as an explicit time-varying environmental state. In \infra, fire, smoke, and temperature are therefore modeled as spatial fields and subsequently rendered into the simulator observations. This design separates hazard evolution from scene graphics, improves reproducibility across navigation policies, and provides a physically grounded state that can be directly used for sensing, risk assessment, and navigation.

\subsection{Scene Inventory Construction}
\label{app:scene_inventory}
The scene inventory provides the spatially grounded world model used by
subsequent fire-scenario generation. Unlike standard ObjectNav annotations,
which are primarily concerned with navigation targets, we recover
\emph{all} semantic instances in each scene. Each recovered instance
is associated with its semantic identity, spatial extent, floor assignment,
and fire-related physical properties. Structural elements are additionally
identified to constrain hazard propagation. As a result, the inventory
provides a unified representation for semantic ignition selection, physical
property grounding, and geometry-aware fire propagation. Next, we take Habitat-HM3D as an example
to show how we construct the scene inventory.

\begin{lstlisting}[
    caption={Abridged example of the generated scene inventory.},
    label={lst:scene_inventory},
    basicstyle=\ttfamily\scriptsize,
    breaklines=true,
    columns=fullflexible,
    keepspaces=true,
    frame=single
]
{
  "scene_id": "4ok3usBNeis",
  "voxel_m": 0.1,
  "instances": [
    {
      "instance_id": 8,
      "category": "chair",
      "aabb_min": [2.1079, -0.5986, -0.6238],
      "aabb_max": [2.8500, 0.4104, 0.0778],
      "structural": false,
      "is_goal": true,
      "flammability": 0.55,
      "smoke_yield": 0.50
    },
    {
      "instance_id": 25,
      "category": "floor",
      "aabb_min": [-0.5948, -0.9355, -0.8143],
      "aabb_max": [3.4623, -0.4186, 6.2657],
      "structural": true,
      "is_goal": false,
      "flammability": 0.0,
      "smoke_yield": 0.0
    },
    ...
  ],
  "build_summary": {
    "n_instances_in_txt": 513,
    "n_instances_recovered": 508,
    "n_structural_instances": 136,
    "n_flammable_instances": 366
  }
}
\end{lstlisting}

\noindent\textbf{Semantic instance recovery.}
For each HM3D scene, we jointly parse the corresponding
\texttt{*.semantic.glb} and \texttt{*.se\allowbreak{}mantic.txt} files to recover all
semantic instances and their geometry. Instance identities are encoded by
per-vertex colors in the semantic mesh. Specifically, the stored
\texttt{uint16} linear RGB values are normalized, converted to sRGB
following IEC~61966-2-1, quantized to 24-bit colors, and matched to the
instance identifiers in \texttt{*.semantic.txt}. Since a single GLB mesh
primitive may contain geometry from multiple semantic instances, we assign
instance labels at the face level and aggregate faces sharing the same
identifier. This procedure recovers the complete instance-level scene
content rather than only the predefined ObjectNav target categories.

\noindent\textbf{Spatial grounding.}
The recovered geometry is transformed into Habitat world coordinates.
For each instance, we compute its axis-aligned bounding box (AABB) and
centroid and associate it with a floor according to its vertical extent.
These quantities provide the spatial support required for ignition
placement and object-level hazard reasoning.

\noindent\textbf{Physical and structural grounding.}
Each semantic category is mapped to fire-related properties, including
\emph{flammability} and \emph{smoke yield}, through a category-level
lookup table. Structural elements, such as floors, walls, ceilings,
windows, and other solid boundaries, are separately marked and rasterized
into a voxelized structural mask at a resolution of
\SI{0.10}{\metre}. This mask is used by the propagation solver to prevent
heat and smoke transport through solid scene geometry.

\noindent\textbf{Inventory representation.}
The resulting inventory is serialized into a machine-readable JSON file. Each recovered instance records its semantic identity, spatial extent, structural role, navigation-target association, and fire-related physical properties. Listing~\ref{lst:scene_inventory} shows an abridged example from one HM3D scene.

\subsection{Fire Semantic Templates \& Fire Plan }
\label{app_fire_templates}

\begin{figure*}[t]
    \centering
    \includegraphics[width=\textwidth]{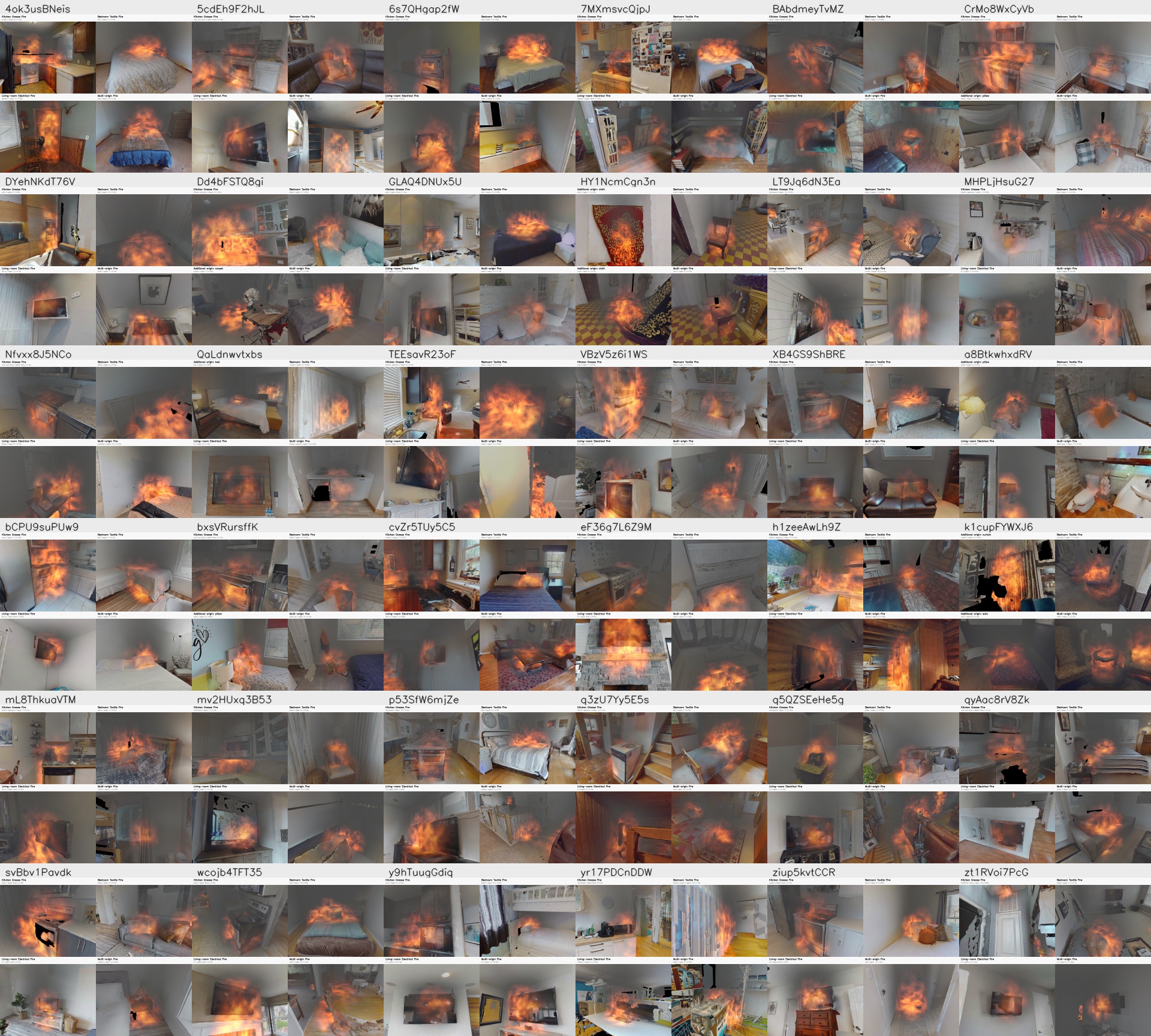}
    \caption{Representative instantiations of the four semantic fire
    templates in \infra.}
    \label{fig:fire_semantic_template}
\end{figure*}

\infra uses semantic fire templates to generate diverse yet reproducible fire scenarios across indoor scenes. We consider four representative templates: \emph{Kitchen Grease Fire},
\emph{Bedroom Textile Fire}, \emph{Living-room Electrical Fire}, and \emph{Multi-origin Fire}. The first three represent localized fires associated with different room and object contexts, whereas the Multi-origin template introduces multiple ignition sources distributed across the scene. Representative examples are shown in Fig.~\ref{fig:fire_semantic_template}.
The examples illustrate how the template definition affects the spatial distribution of flame and smoke while preserving the geometry and semantics of the underlying indoor environment. In the following, we describe the procedure for generating diverse fire plans from these templates.

\noindent \textbf{Ignition Candidate construction.}
For a template $c$, we first construct a candidate set
$\mathcal{E}_c \subseteq \mathcal{O}$ from the scene inventory.
Each template defines a set of preferred semantic categories together
with fallback categories. Preferred categories encourage semantically
consistent ignition placement, while the fallback set ensures that a
valid fire scenario can still be generated when the preferred objects
are absent from a particular scene. Structural and non-combustible
objects are excluded from the candidate set.

Ignition objects are not selected uniformly at random. Instead, we borrow a physics-inspired prior motivated by two observations on real fire scenarios: more combustible objects are more likely to ignite and sustain combustion, while different fire scenarios are typically associated with distinct object categories and room contexts. Therefore, this design can generate semantically coherent and physically plausible benchmark scenarios. 

\noindent \textbf{Primary ignition sampling.}
Candidate objects are sampled according to their material-dependent
flammability rather than uniformly. Let $w_i$ denote the flammability
assigned to candidate object $i$. The probability of selecting $i$ as
an initial ignition source is
\begin{equation}
P(i\mid c)
=
\frac{w_i}
{\sum_{j\in\mathcal{E}_c} w_j},
\qquad
i\in\mathcal{E}_c.
\label{eq:FireWorld-primary-ignition}
\end{equation}
Thus, objects that are more likely to sustain combustion receive a
higher ignition probability while the semantic template constrains the
overall scenario context.

\noindent \textbf{Secondary ignition sampling.}
For templates requiring additional ignition sources, we additionally
consider spatial proximity to an already selected anchor source.
Given an anchor $i$, a secondary source $j$ is sampled according to
\begin{equation}
P(j\mid i,c)
\propto
w_j\,
\psi\!\left(
    \left\|
    \mathbf{p}_j-\mathbf{p}_i
    \right\|_2
\right)
\mathbf{1}\!\left[\ell_j=\ell_i\right],
\label{eq:FireWorld-secondary-ignition}
\end{equation}
where $\mathbf{p}_j$ and $\ell_j$ denote the position and floor index of
candidate $j$, respectively, and $\psi(\cdot)$ is a distance-weighting
function. This formulation favors nearby combustible objects on the same
floor, producing spatially coherent fire clusters rather than independent
random ignition points. Depending on the template, selected sources can
be activated immediately or after a template-defined delay, supporting
both simultaneous and staged ignition.


\noindent \textbf{Propagation Configuration and Plan Representation.}
Three intensity presets, \(q \in \{\textit{light},\allowbreak
\textit{medium},\allowbreak
\textit{severe}\}\) control the primary-source temperature, per-ignition fuel mass, and simulated duration across all four templates. It further specifies the downstream smoke-generation and propagation parameters, including ignition thresholds, flame-spread and ceiling-jet rates, buoyancy, thermal diffusion, decay, and ambient cooling. Together with the scenario template, these values instantiate \(\boldsymbol{\theta}_{\mathrm{prop}}\) and thereby govern the
evolution of the flame, smoke, and temperature fields. The resulting fire plan is serialized as a JSON file that records the scenario type, intensity, seed, propagation parameters \(\boldsymbol{\theta}_{\mathrm{prop}}\), and the
source-level attributes of each ignition in \(\mathcal{I}\), including
its world position, radius, temperature, ignition time, and fuel mass.
The plan is both machine-readable and human-editable, allowing users to
add ignition sources or modify their timing and strength without changing the simulation pipeline. Automatically generated and edited plans are processed by the same propagation model, enabling controlled scenario variations under a consistent simulation procedure.

\subsection{Temporal Evolution of Fire Scenarios}
\begin{figure}[t]
\centering
\includegraphics[width=\columnwidth]{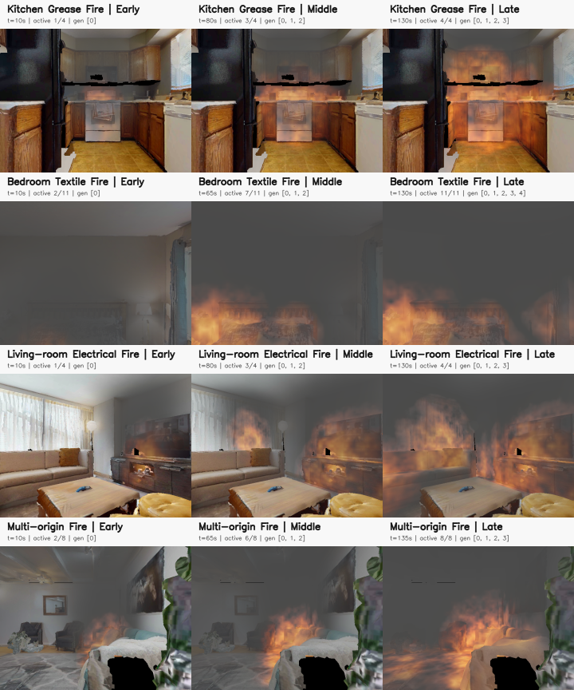}
\caption{Temporal evolution of representative fire scenarios. Each row shows the early, middle, and late stages of one semantic template.}
\label{fig:fire_sequence}
\end{figure}

Fig.~\ref{fig:fire_sequence} further illustrates the temporal evolution
of the same four template types at representative early, middle, and
late stages. Unlike static hazard placement, fire in \infra evolves as
a time-varying environmental process. As the simulation progresses,
active ignition sources generate flame, heat, and smoke, which
subsequently propagate through spatially connected regions according to
the physics-inspired voxel model described in
Sec.~\ref{sec:FireWorld-voxel-propagation}. The sequences highlight both temporal and scenario-level diversity.
Localized templates exhibit progressive growth around their semantic
ignition regions, while the multi-origin configuration produces a
broader and more spatially heterogeneous hazard distribution due to
multiple simultaneously or sequentially active sources. These
time-varying fields are subsequently baked into the fire-scene timeline
and replayed during navigation, allowing agents to encounter different
hazard conditions as an episode progresses.

\subsection{Time Overhead}
\label{app:time_overhead}

\textbf{Baking Time of Fire Timelines.}
Fire propagation is precomputed offline and therefore does not introduce
latency into the online navigation loop. Across 36 fire timelines,
FireWorld requires 1.502 hours in total, corresponding to 150.2\,s per
timeline on average. More importantly, the baking process achieves
$3.98\times$ real-time simulation throughput, enabling dynamic fire
scenarios to be generated efficiently before evaluation, as summarized
in Table~\ref{tab:fireworld_runtime}.

\noindent \textbf{Online Rendering Time.}
We measure the rendering latency using two agents with $640\times480$
observations, excluding perception, mapping, and planning. The
\texttt{navigation\_fast} mode used in our benchmark requires only
74.85\,ms per joint observation, corresponding to 13.36 FPS.
Thus, although FireWorld introduces additional rendering computation,
it remains sufficiently fast for online embodied navigation. The
full-quality mode achieves 4.43 FPS and is mainly used for
high-fidelity visualization. Detailed runtime results are reported in
Table~\ref{tab:fireworld_runtime}.

\section{Fire Propagation Details}
\label{app_fire_simulation}

We provide additional details of the physics-inspired voxel
propagation model described in
Sec.~\ref{sec:FireWorld-voxel-propagation}.
The environment is discretized into a regular voxel grid with
spacing \(h=0.15\,\mathrm{m}\), and hazard evolution is simulated
with a fixed time step of \(\Delta t=0.5\,\mathrm{s}\).
The resulting hazard fields are stored at \(1\,\mathrm{s}\)
intervals for online navigation.

At simulation step \(n\), the local fire state of voxel \(i\)
is represented as
\begin{equation}
    \mathbf{x}_i^n =
    \left(F_i^n,T_i^n,L_i^n,S_i^n\right),
    \label{eq:app-fire-state}
\end{equation}
where \(T_i\) denotes temperature in degrees Celsius, and
\(F_i,L_i,S_i\in[0,1]\) denote the normalized fuel level,
flame intensity, and relative smoke density, respectively.
Initial fuel levels are assigned according to object
flammability within their voxelized bounding boxes.
The smoke field represents a relative density used for
hazard representation and sensor synthesis rather than
an absolute soot mass concentration.

At each simulation step, the hazard state is updated through
three stages: (i) heat and smoke transport,
(ii) combustion and local flame spread, and
(iii) dissipation and source forcing.

\noindent\textbf{Heat and smoke transport.}
Heat and smoke diffuse between neighboring voxels.
For either field \(u\in\{T,S\}\), the diffusion update
at an interior nonstructural voxel is
\begin{equation}
    u_i^{j+1}
    =
    u_i^j+
    \frac{D_u\delta t_u}{h^2}
    \sum_{k\in\mathcal{N}_6(i)}
    \left(u_k^j-u_i^j\right),
    \label{eq:app-heat-diffusion}
\end{equation}
where \(\mathcal{N}_6(i)\) denotes the six face-sharing
neighbors of voxel \(i\), \(D_u\) is the corresponding
diffusion coefficient, and \(\delta t_u\) is the diffusion
substep chosen for numerical stability.
Structural boundaries constrain heat transport by maintaining
wall and ceiling cells at ambient temperature \(T_a\) and
attenuating temperature increments at floor cells.
Smoke transport uses a separate boundary treatment.

To approximate buoyancy-driven transport, a fraction of
excess heat is transported upward from voxels satisfying
\(T_i>T_a+5\,^{\circ}\mathrm{C}\), accompanied by a smaller
upward redistribution of smoke.
Horizontal mixing within the uppermost four voxel layers
further approximates plume spreading beneath the ceiling.
Together, these mechanisms capture characteristic vertical
and lateral transport of heat and smoke.

\noindent\textbf{Combustion and local flame spread.}
A voxel becomes eligible for combustion when it lies within
the permitted spread region, contains sufficient fuel, and
its temperature exceeds the ignition threshold.
The combustion indicator is defined as
\begin{equation}
    I_i =
    \mathbf{1}[i\in\mathcal{R}_{\mathrm{spread}}]
    \mathbf{1}[F_i>F_{\min}]
    \mathbf{1}[T_i^{\mathrm{tr}}>T_{\mathrm{ig}}],
    \label{eq:app-ignition}
\end{equation}
where \(\mathcal{R}_{\mathrm{spread}}\) denotes the permitted
spread region and \(T_i^{\mathrm{tr}}\) is the temperature
after transport.

The local fuel consumption is computed as
\begin{equation}
    b_i =
    I_i\min\left(0.6,\,
    k_b\Delta t F_i A_i\right),
    \label{eq:app-combustion}
\end{equation}
where \(k_b\) is the burn-rate coefficient and \(A_i\)
is a bounded multiplier derived from the mean fuel level
in the neighboring region.
Combustion reduces the local fuel level and generates
additional heat, flame, and smoke in proportion to
\(b_i\), subject to field-specific bounds.

Active flames heat adjacent combustible voxels and preheat
nearby objects over a finite range, enabling secondary
ignition when the combustion conditions are satisfied.
Once an object ignites, its flame front advances through
face-connected voxels within the object.
Floor-level spread is modeled separately using a
source-centered region whose radius increases with source
age up to a prescribed limit.

\noindent\textbf{Dissipation and source forcing.}
After combustion, temperature gradually relaxes toward
ambient conditions, while flame intensity and smoke density
decay over time:
\begin{equation}
    \begin{aligned}
        T_i^{\mathrm{d}} &=
        T_a+(T_i^{*}-T_a)e^{-\lambda_T\Delta t},\\
        L_i^{\mathrm{d}} &=
        (1-\lambda_L\Delta t)L_i^{*},\\
        S_i^{\mathrm{d}} &=
        (1-\lambda_S\Delta t)S_i^{*},
    \end{aligned}
    \label{eq:app-dissipation}
\end{equation}
where superscripts \(\ast\) and \(\mathrm{d}\) denote the
states before and after dissipation, respectively.
The coefficients \(\lambda_T,\lambda_L,\lambda_S\) control
the rates of cooling, flame decay, and smoke dissipation.
Specifically, \(\lambda_T=0.005\,\mathrm{s}^{-1}\),
while \(\lambda_S\) is configurable.
The flame decay rate is \(0.01\,\mathrm{s}^{-1}\)
when \(F_i>0.05\) and \(0.25\,\mathrm{s}^{-1}\) otherwise,
reflecting faster flame decay as fuel is depleted.

Finally, active ignition sources specified by the fire plan
maintain local lower bounds on temperature, fuel level,
and flame intensity, while injecting smoke according to
the prescribed yield.
Sources remain active after ignition by default, with
optional finite activation durations.
The resulting state forms \(\mathbf{x}_i^{n+1}\), and
the procedure is repeated to generate the time-varying
hazard fields used for synchronized rendering and
multimodal sensor synthesis.

Overall, this lightweight formulation captures key
mechanisms of fire evolution, including heat transport,
buoyancy, combustion, secondary ignition, and dissipation,
without requiring full computational fluid dynamics.
It provides spatially structured and temporally evolving
hazard fields for scalable embodied navigation evaluation.

\section{Details on Physical Validity}
\label{app:physical_validity}

To complement the physical validity assessment in
Section~\ref{sec:physical_fidelity_eval}, we provide additional
details on model calibration and representative comparisons
illustrating the physical behavior of \infra across different
fire conditions.

\noindent\textbf{Experimental setup.}
The evaluation includes closed-door Tests~01, 07, 08, and~13
and open-door Tests~09, 14, 15, and~18.
Each case is reconstructed using the reported compartment
geometry, door configurations, fire-source locations, and
time-varying heat release rates derived from fuel-supply records.
Model predictions and experimental measurements are aligned
at matched probe locations and optical paths with a 10~s
sampling interval.

Following Section~\ref{sec:physical_fidelity}, we calibrate the heat-transport parameters using NIST/NRC Tests~02
and~03~\cite{hamins2006, fds_nrc_output}, the primary smoke-transport parameters using FAA cargo-compartment fire measurements~\cite{faaCargoExpData}, and the
doorway-exchange parameters using Test~03.
The calibrated parameters are held fixed across the eight
evaluation cases without case-specific retuning.
Experimental measurements serve as the physical reference,
while archived FDS predictions provide a high-fidelity
simulation baseline.

\begin{figure}[t]
  \centering
  \includegraphics[width=\linewidth]
  {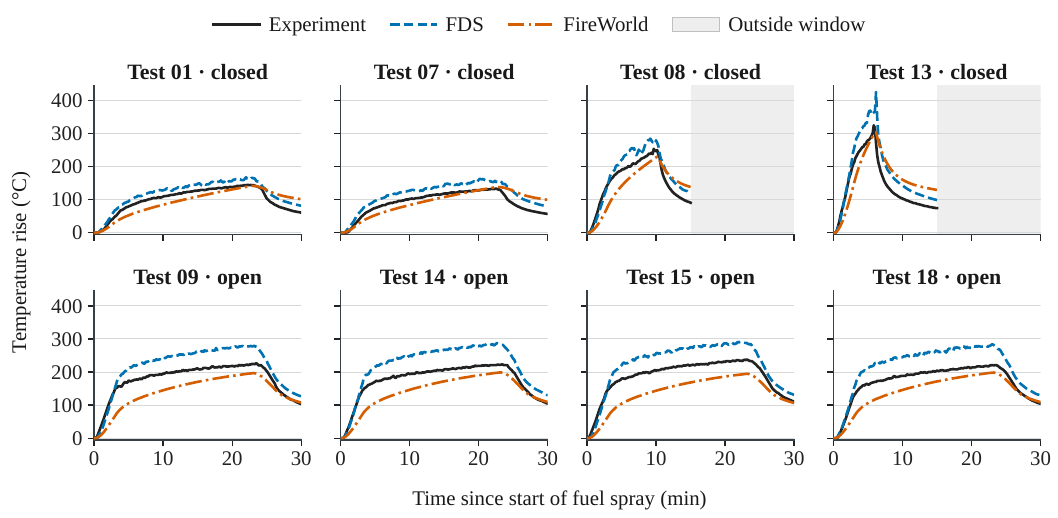}
  \caption{Representative temperature histories at a fixed
  upper probe (Tree~1, level~10; height 3.50~m) across eight
  NIST/NRC compartment-fire tests~\cite{hamins2006}.
  Time and temperature rise are referenced to fuel-spray onset.
  Shading indicates periods outside the common comparison window.}
  \label{fig:supp_heat_traces}
\end{figure}

\noindent\textbf{Heat transport.}
Figure~\ref{fig:supp_heat_traces} presents representative
temperature histories at a fixed upper probe across eight
NIST/NRC compartment-fire tests~\cite{hamins2006}.
Experiments and FDS provide measured and simulated
thermocouple readings, respectively, while \infra samples
local gas temperature at the corresponding location.
Across both open- and closed-door conditions, \infra captures
the characteristic heating and cooling patterns observed
in experiments and FDS, including rapid temperature rise
and decay in Tests~08 and~13 and sustained heating followed
by cooling in the open-door cases.
For example, in Test~13, the measured temperature rise peaks
at \(324\,^{\circ}\mathrm{C}\) at 350~s, while \infra and FDS
predict peaks of \(303\,^{\circ}\mathrm{C}\) and
\(425\,^{\circ}\mathrm{C}\), with delays of 10 and 20~s,
respectively.
These comparisons illustrate \infra's ability to capture
characteristic thermal dynamics despite differences in
temperature magnitude and peak timing.

\begin{figure}[t]
  \centering
  \includegraphics[width=\linewidth]
  {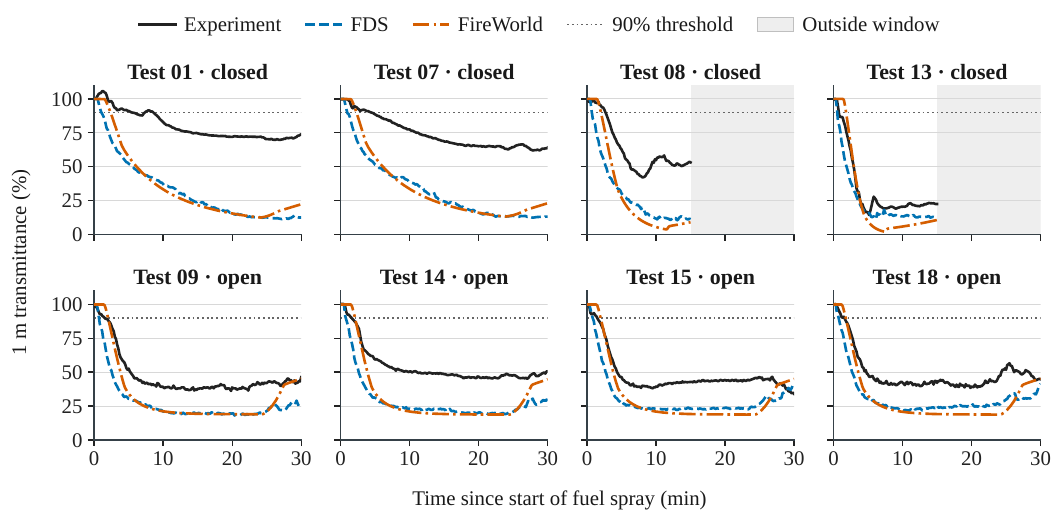}
  \caption{Representative measured and simulated near-ceiling
  light transmittance histories across eight NIST/NRC
  compartment-fire tests~\cite{hamins2006}, normalized to
  a 1~m optical path. The dotted line denotes the 90\%
  transmittance threshold for obscuration onset.}
  \label{fig:supp_smoke_traces}
\end{figure}

\noindent\textbf{Optical attenuation.}
Figure~\ref{fig:supp_smoke_traces} illustrates the temporal
evolution of smoke-induced optical attenuation across the
same eight compartment-fire tests.
\infra captures the characteristic reduction in transmittance
as smoke accumulates, followed by partial recovery in several
cases. Its temporal profiles closely follow FDS under both
open- and closed-door conditions, although both models
predict stronger attenuation than measured, particularly
in Tests~01 and~07.
Obscuration onset is defined as the time of the first of two
consecutive 10~s readings at or below 90\% transmittance,
characterizing the timing of optical degradation rather
than its magnitude.
This optical criterion does not represent a safety threshold.
Shaded regions indicate periods outside the common comparison
window: 900~s for Tests~08 and~13 and 1,800~s for the
remaining tests.

\noindent\textbf{Material-front progression.}
As an illustrative example of material response under
prescribed heating, Fig.~\ref{fig:fireworld-physical-validity}(b)
compares front progression along a polymethyl methacrylate
(PMMA) panel.
\infra uses archived FDS wall-temperature histories as input,
and the cumulative length of the contiguous activated region
is measured along the panel centerline.
The FDS front is identified by sustained surface pyrolysis.
\infra captures the overall progression timescale and reaches
a similar final front extent and completion time, although
its intermediate progression is smoother than that of FDS.
Together, these representative comparisons illustrate
\infra's ability to capture key thermal, optical, and
conditional material-response characteristics relevant
to embodied navigation, while characterizing the fidelity
and limitations of its lightweight hazard model.

\section{Fire Sensor Data Synthesis}
\label{app_fire_sensor_simulation}
\subsection{Degraded Sensing}
\label{app_degraded_sensing}
Fire dynamics affect not only where a robot can safely move but also what it can reliably perceive. Dense smoke and elevated temperatures can substantially alter the performance of sensing modalities commonly used for robotic navigation. Experimental studies have evaluated visible and infrared cameras, LiDAR, depth cameras, sonar, and radar under fire-smoke conditions, demonstrating that sensing reliability varies considerably across modalities and environmental conditions~\cite{starr2014sensors,prabhakara2023high,lu2020see,wagner2026fire}. Thermal imaging and radar can provide complementary information when visible-spectrum observations become unreliable; prior firefighting-robot systems, for example, have combined thermal infrared vision with FMCW radar to recover scene structure through dense smoke~\cite{kim2015firefighting}. These observations motivate a fire-navigation benchmark in which the evolving physical hazard state is explicitly coupled to the agent's observation process, rather than treating fire solely as a visual effect or a static cost region. 

\subsection{Representative Sensor Observations}
\begin{figure}[t]
    \centering
    \includegraphics[width=\linewidth]{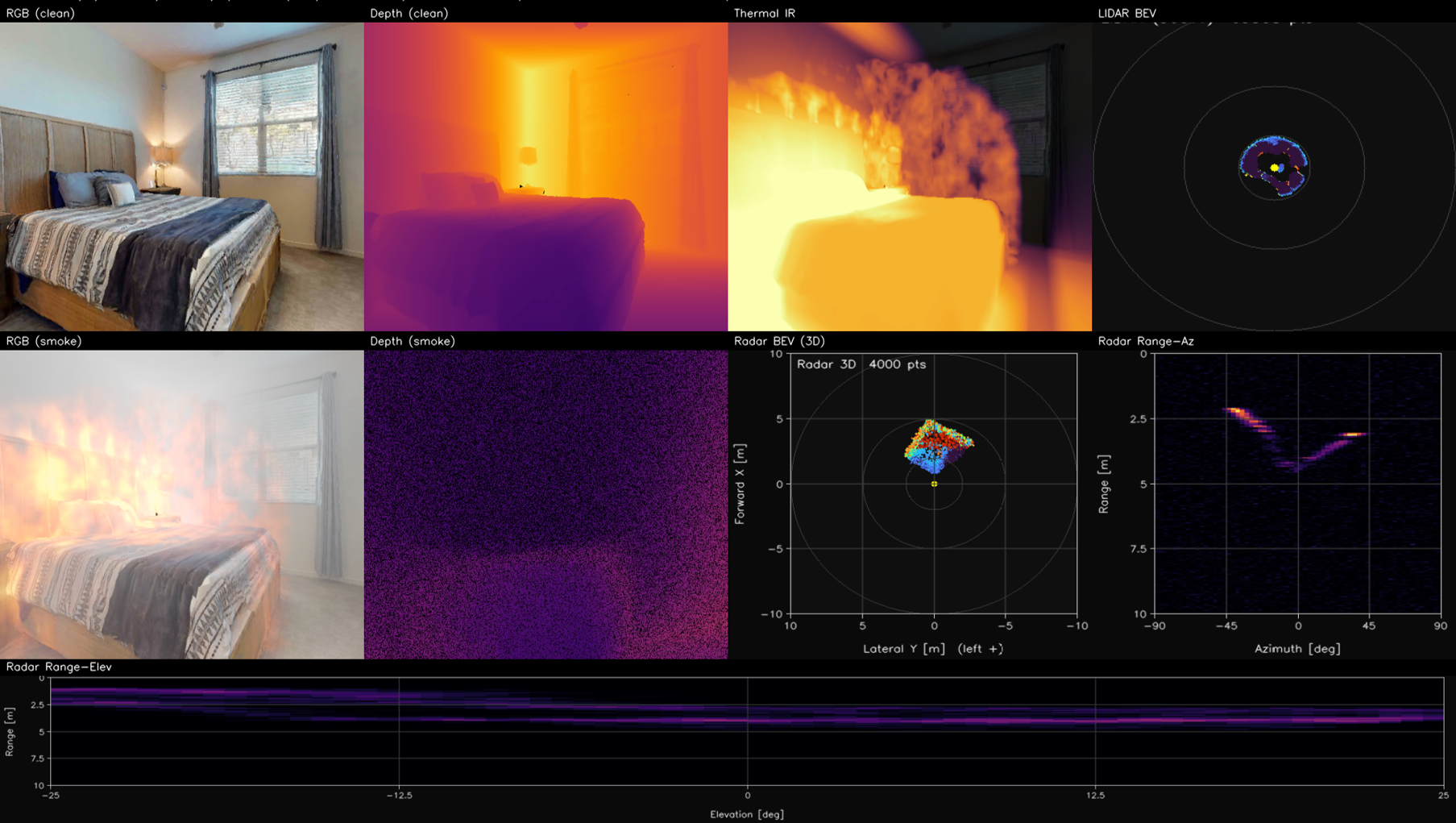}
    \caption{Representative multi-modal observations for a bed-search scenario under dynamic fire.}
    \label{fig:bed_observation}
\end{figure}

\begin{figure}[t]
    \centering
    \includegraphics[width=\linewidth]{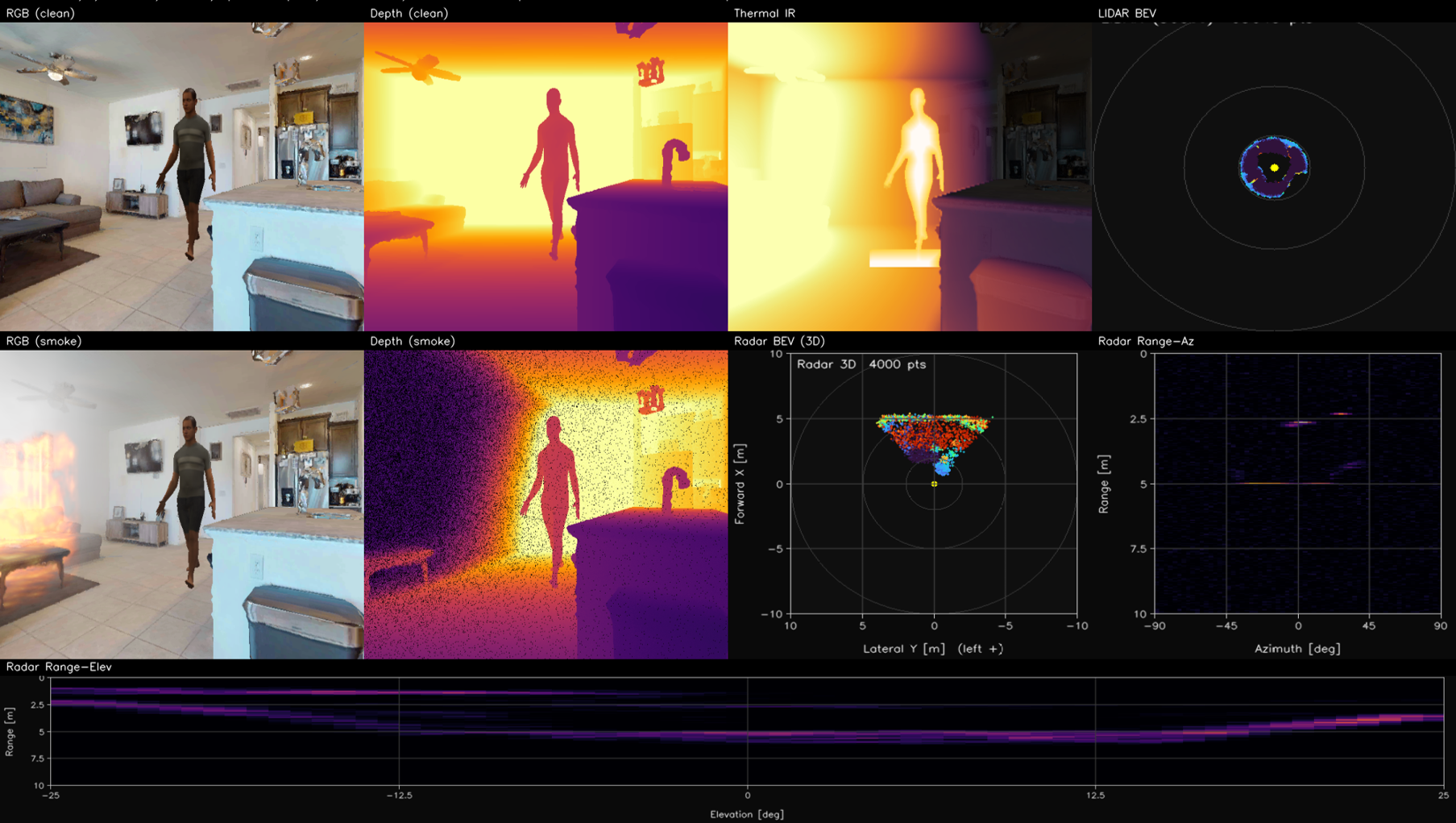}
    \caption{Representative multi-modal observations for a human-search scenario under dynamic fire.}
    \label{fig:person_observation}
\end{figure}

Figs.~\ref{fig:bed_observation} and~\ref{fig:person_observation} show representative multi-modal observations generated by the \infra fire-sensor suite for object- and human-search scenarios, respectively. RGB, depth, thermal, and radar-based observations are synthesized from the same synchronized fire state, providing complementary visual, geometric, and thermal cues under fire-induced sensing degradation. These examples illustrate how \infra couples the evolving hazard field with the agent's observation process while preserving cross-modal spatial and temporal consistency.

\section{PersonNav Dataset Construction}
\label{app:personnav}
\textbf{Person target placement.}
We instantiate the category-extensible pipeline using a static humanoid asset to represent the \emph{person} category. Candidate placement locations are filtered according to navigability, collision, and scene-consistency constraints. Unlike scene-native ObjectNav targets, person locations are not derived from the original semantic annotations, reducing reliance on conventional object--room and object--object co-occurrence priors.

\noindent \textbf{Evaluation viewpoint generation.}
Candidate evaluation viewpoints are sampled on a 5-cm Cartesian lattice within 0.20--1.10 m of the humanoid ground projection and filtered according to navmesh connectivity, navmesh snap error, height consistency, and unobstructed line of sight. An independent half-cell-offset probe lattice is used to verify viewpoint coverage. Specifically, every retained close-stop probe that is both visible and navigable must lie within a geodesic distance of 0.15 m from at least one evaluation viewpoint, providing a 0.05 m margin below the 0.20 m success threshold.

\noindent \textbf{Runtime integration.}
At runtime, the humanoid asset is instantiated at the episode goal pose before the first RGB-D observation is processed. Neither the goal pose nor the evaluation viewpoints are exposed to the navigation policy. Person detections are converted into RGB-D point clouds and projected into the same semantic goal map used for scene-native ObjectNav categories. The same planning procedure and STOP logic are applied to both scene-native and externally instantiated targets, without introducing a person-specific navigation branch.

\section{Baseline Details}
\label{app:baseline}

\subsection{Global Planning Baselines}
\label{app:global_planner}

\noindent \textbf{Random Sampling (Random).}
Random Sampling selects long-term goals stochastically from navigable and reachable locations in the current map. This strategy does not explicitly consider exploration utility, navigation cost, hazard information, or inter-robot coordination.

\noindent \textbf{Cooperative Greedy (Nearest / Fill)~\cite{visser2013discussion}.}
We consider two greedy frontier-selection strategies. The \emph{Nearest-Frontier Greedy} (Nearest) assigns each robot to the reachable frontier with the minimum navigation cost, while the \emph{Largest-Frontier Greedy} (Fill) selects the reachable frontier with the largest frontier region.

\noindent \textbf{Cost--Utility (Co-UT)~\cite{julia2012comparison}.}
Cost--Utility balances frontier exploration utility against navigation cost. Each candidate frontier $f\in\mathcal{F}_t$ is scored as
\begin{equation}
S_{\mathrm{CU}}(f)
=
U(f)-\lambda_{\mathrm{CU}}C(f),
\end{equation}
where $U(f)$ denotes the utility determined by frontier size, $C(f)$ represents the distance from the robot to the frontier, and $\lambda_{\mathrm{CU}}$ controls the trade-off between exploration utility and navigation cost. Each robot independently selects the frontier with the highest $S_{\mathrm{CU}}(f)$.

\begin{figure}[t]
\centering
\includegraphics[width=\columnwidth]{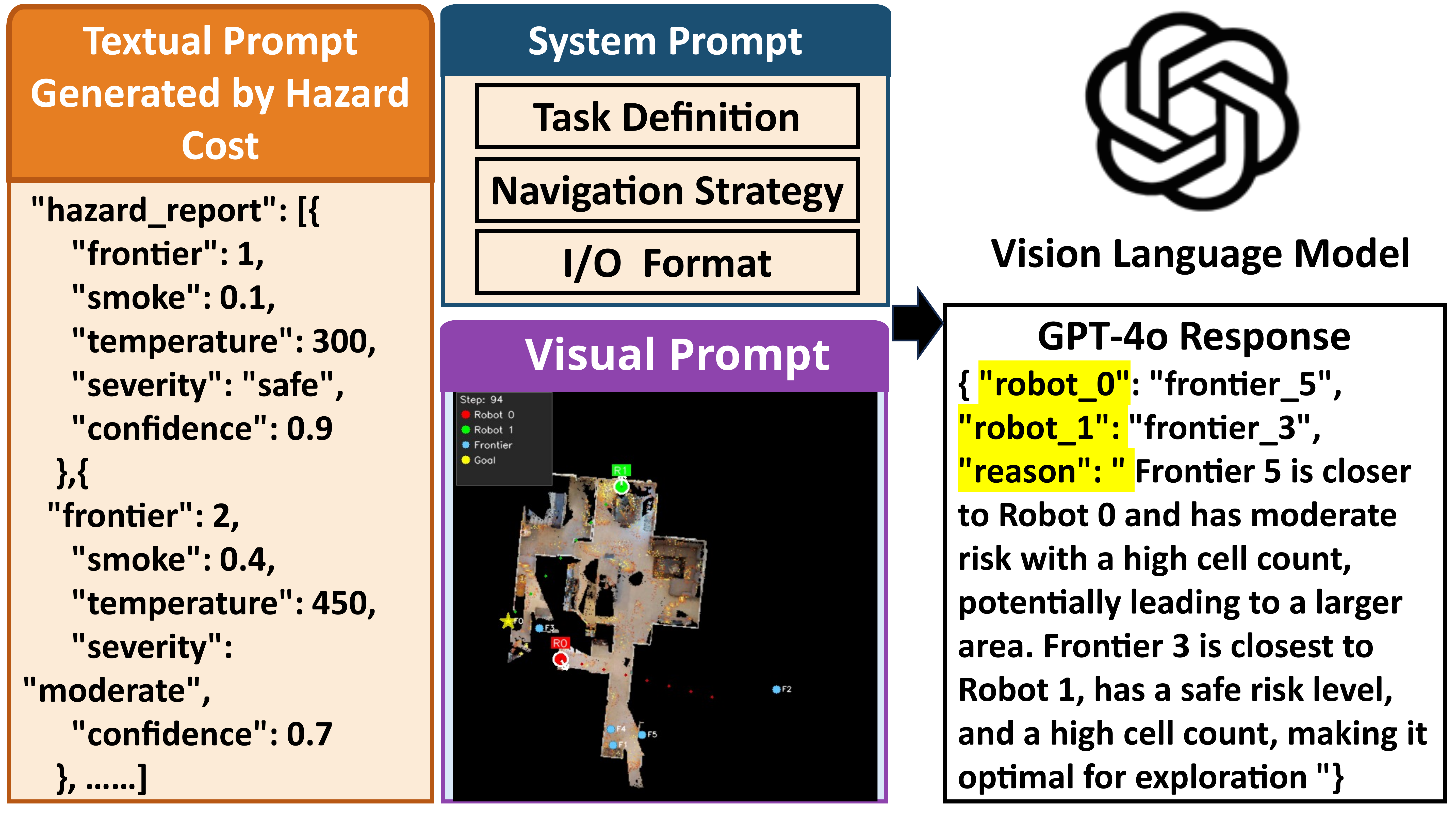}
\caption{Multi-modal prompt design for VLM-based global planner.}
\label{fig:multimodal_prompt}
\end{figure}

\noindent \textbf{VLM-Based Planner.}
Beyond conventional frontier assignment strategies, we additionally consider recent representative navigation approaches~\cite{yu2026conavgpt,shen2025enhancing} as strong VLM-based baselines. These methods leverage vision-language models for high-level spatial and semantic reasoning and long-term navigation decisions. At each global planning step, the VLM receives the updated multi-modal prompt, which includes both semantic cues and hazard information, and assigns a long-term frontier goal to each robot. The assignment jointly considers two objectives: (i) maximizing exploration efficiency by reducing inter-robot redundancy and leveraging the potential semantic relevance between candidate frontiers and the target, and (ii) mitigating fire exposure by favoring lower-risk frontiers with higher perception confidence. The VLM receives a compact yet expressive prompt consisting of a visual input and a textual input. An example of the multi-modal prompt is presented in Fig.~\ref{fig:multimodal_prompt}. 

\noindent \textbf{Visual prompt.}
The visual input is a top-down global map rendered from the merged hazard-aware 3D point cloud and aligned with the 2D obstacle--hazard exploration map. Robot positions and identifiers are explicitly marked, while all candidate frontiers are highlighted and labeled. This representation integrates geometric structure, semantic context, and multi-robot configuration for global spatial reasoning. Compared to prior VLM-based frameworks such as CoNavGPT~\cite{yu2026conavgpt} and MCoCoNav~\cite{shen2025enhancing}, which evaluate frontier clusters and assign a single waypoint per robot using separate visual inputs, ~\system uses a single aggregated visual input and
performs one global reasoning step to generate frontier decisions for all robots, enabling coordinated long-horizon
planning without sequential frontier inference.

\noindent \textbf{Textual prompt.}
The textual input consists of a system prompt defining the fire-response navigation task and a frontier-level hazard report in JSON format. The system prompt specifies the mission objective, multi-robot setting, map semantics, and output constraints, while the hazard report summarizes estimated smoke density, temperature, hazard severity, and confidence for each frontier.


Importantly, for all global planners, hazard awareness is incorporated as a soft preference rather than a hard exclusion criterion, since the target may lie within or beyond a hazardous region. Higher-risk frontiers therefore remain selectable when they exhibit strong semantic relevance or are necessary for continued exploration. If no preferable frontier is available, fallback goals are selected from explored regions with relatively low estimated risk.

\subsection{Local Planning Baselines}
\label{app:local_planner}

\noindent \textbf{Fast Marching Method (FMM)~\cite{sethian1996fast}.}
FMM computes a path to the assigned goal by propagating an arrival-time field over the navigable space. To incorporate fire risk, we modulate the propagation speed using the hazard map:
\begin{equation}
    F(x) = \frac{1}{1+\alpha H(x)},
\end{equation}
where $H(x)$ denotes the aggregated hazard level and $\alpha$ controls the trade-off between safety and efficiency. Higher-risk regions therefore induce slower propagation and larger traversal costs, biasing the resulting path toward safer areas. The local trajectory is obtained by following the negative gradient of the arrival-time field.

\noindent \textbf{A*~\cite{hart1968formal}.}
A* performs deterministic grid-based graph search from the robot's current position to the assigned goal using the same occupancy representation and traversability constraints. In the hazard-aware setting, its edge or cell costs are augmented using the same hazard representation employed by risk-aware FMM.

\noindent \textbf{PointNav DD-PPO (PointNav)~\cite{wijmans2020ddppo}.}
PointNav DD-PPO uses a frozen pretrained PointNav policy for local navigation. The assigned global goal is converted into the point-goal representation required by the policy, which then predicts navigation actions from its sensory observations. Because the pretrained policy does not receive hazard information, it is treated as a risk-blind learned planner.

\begin{table*}[t]
\centering
\caption{Physical and empirical grounding of \infra.}
\label{tab:physical_grounding}
\small
\renewcommand{\arraystretch}{1.15}
\setlength{\tabcolsep}{5pt}

\begin{tabularx}{\textwidth}{
|p{0.18\textwidth}
|p{0.22\textwidth}
|X|}
\hline
\textbf{Stage} &
\textbf{Grounding} &
\textbf{\infra realization} \\
\hline

Scene and material inputs &
Physical attributes &
Object geometry, structural boundaries, flammability,
and smoke yield. \\
\hline

Fire initialization &
Physical source conditions &
Ignition location and time, source temperature,
fuel mass, and intensity. \\
\hline

Hazard evolution &
Physics-inspired mechanisms &
Heat diffusion, buoyancy, ignition, fuel consumption,
flame and smoke generation, dissipation, and cooling. \\
\hline

Multimodal sensor synthesis &
Physical principles and empirical studies &
Smoke-dependent optical degradation, temperature-derived
thermal observations, and radar-like observations
approximating smoke-resilient sensing. \\
\hline

Model calibration and validation &
Experimental measurements and FDS references &
Thermal and smoke-model calibration, fixed-parameter
evaluation, and conditional material-front comparison. \\
\hline

\end{tabularx}
\end{table*}

\section{Physical Grounding and Scope}
\label{sec:physical_grounding}

\noindent\textbf{Physical grounding.}
\infra is designed as a physics-grounded infrastructure for
embodied navigation under dynamic fire environments. Its physical grounding encompasses four
complementary aspects: (1) physically meaningful scene, material,
and fire-source attributes; (2) physics-inspired mechanisms
governing hazard evolution; (3) hazard-coupled sensor synthesis
motivated by physical behavior and empirical studies; and (4) model calibration and
physical validation using real-fire measurements and high-fidelity
FDS references. As demonstrated in
Section~\ref{sec:physical_fidelity_eval}, \infra captures key
thermal, optical, and conditional material-response characteristics
of indoor fires. Table~\ref{tab:physical_grounding} summarizes
these sources of physical and empirical grounding.

\noindent\textbf{Intended scope.}
\infra bridges the gap between purely visual hazard augmentation
and engineering-grade fire simulation. Rather than pursuing
CFD-level predictive accuracy, it captures navigation-relevant
fire characteristics through geometry-aware and temporally
evolving hazard fields. This design balances physical fidelity
and computational efficiency, enabling scalable and reproducible
evaluation of embodied perception and navigation.

\begin{figure}[t]
  \centering
  \includegraphics[width=0.8\columnwidth]{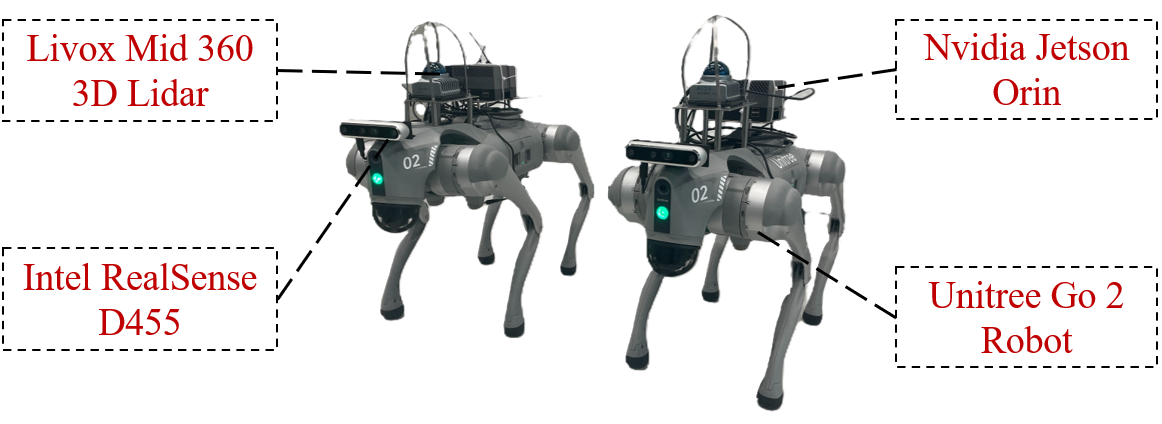}
  \caption{Unitree Go2 quadruped robots with an Intel RealSense D455 RGB-D camera and a Livox Mid 360 LiDAR.}
  \label{fig:robots}
\end{figure}

\begin{figure}[t]
\centering
\includegraphics[width=\columnwidth]{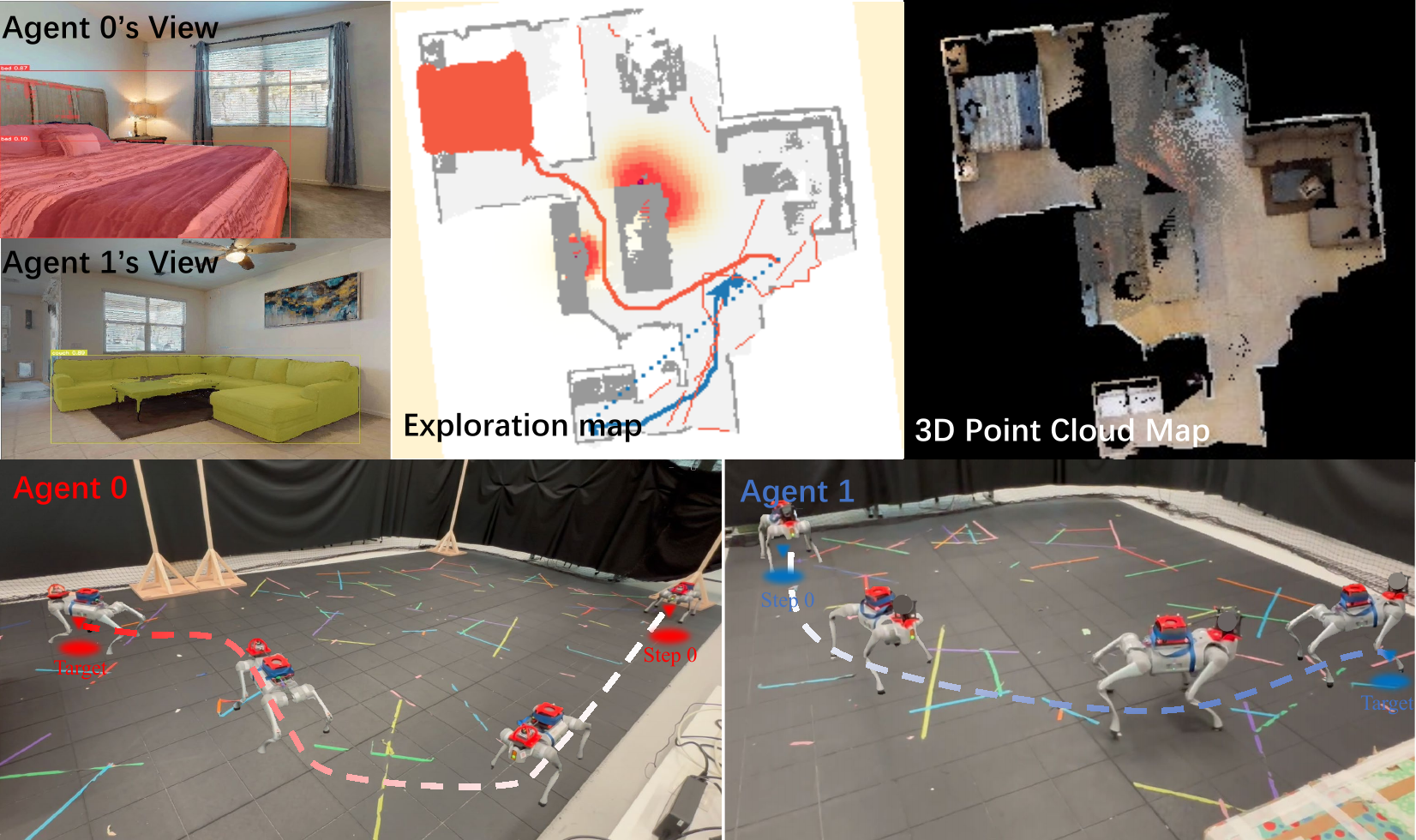}
\caption{ Real-world multi-robot navigation to find a
bed. It shows the first-person RGB images, the exploration map, and the 3D point cloud map.}
\label{fig:real_world_navigation_bed}
\end{figure}

\section{Detailed Experimental Results}
This section provides detailed experimental results supporting the evaluation presented in the paper. Table~\ref{tab:hazard_free_vs_fire} compares different global--local planner combinations under hazard-free and dynamic-fire conditions for both ObjectNav and PersonNav. Table~\ref{tab:fire_overall} reports the overall performance of \system under dynamic fire, covering task success, navigation efficiency, and hazard exposure.

\begin{table*}[t]
\centering
\caption{
Performance comparison under hazard-free and dynamic-fire conditions. Results are averaged over three random seeds, except for GPT-4o-based configurations (marked with †), which are evaluated using a single seed due to API costs. Higher SR and SPL are better, while lower DTG, NS, AHE, and SHER are better. AHE and SHER are reported only under dynamic fire. Bold and underlined values denote the best and second-best results, respectively, within each task and condition.
}

\label{tab:hazard_free_vs_fire}

\setlength{\tabcolsep}{2.8pt}
\renewcommand{\arraystretch}{1.05}

\begin{tabular}{llcccccccccc}
\toprule
& &
\multicolumn{4}{c}{Hazard-Free} &
\multicolumn{4}{c}{Dynamic Fire} &
\multicolumn{2}{c}{Safety under Fire} \\
\cmidrule(lr){3-6}
\cmidrule(lr){7-10}
\cmidrule(lr){11-12}

Global &
Local &
SR $\uparrow$ &
SPL $\uparrow$ &
DTG (m) $\downarrow$ &
NS $\downarrow$ &
SR $\uparrow$ &
SPL $\uparrow$ &
DTG (m) $\downarrow$ &
NS $\downarrow$ &
AHE (\%) $\downarrow$ &
SHER (/10k) $\downarrow$ \\

\midrule

\multicolumn{12}{l}{\textit{ObjectNav}} \\

Nearest & FMM
& \underline{58.3\%}
& .276
& 1.830
& 214.9
& 16.50\%
& .091
& 4.095
& 320.5
& 10.63
& \underline{.47} \\

Nearest & A$^*$
& 37.0\%
& .220
& 3.063
& 295.7
& 21.00\%
& .121
& 3.701
& 309.9
& 11.60
& 1.37 \\

Nearest & PointNav
& 49.3\%
& .281
& 2.069
& 264.8
& 36.50\%
& .231
& 2.515
& 239.9
& 9.55
& 2.92 \\

\addlinespace

Co-UT & FMM
& 56.2\%
& .259
& 1.982
& \underline{214.6}
& 17.00\%
& .087
& 4.332
& 333.5
& 9.37
& .75 \\

Co-UT & A$^*$
& 35.7\%
& .188
& 2.922
& 298.5
& 20.50\%
& .107
& 4.296
& 320.0
& 10.66
& .78 \\

Co-UT & PointNav
& 53.0\%
& \underline{.286}
& 1.945
& 246.4
& 41.00\%
& .238
& 2.538
& 226.2
& 8.95
& 3.76 \\

\addlinespace

Fill & FMM
& \textbf{59.7\%}
& .285
& \underline{1.623}
& \textbf{197.1}
& 20.50\%
& .114
& 3.920
& 311.7
& 9.61
& .56 \\

Fill & A$^*$
& 35.7\%
& .194
& 3.169
& 293.9
& 20.50\%
& .111
& 3.591
& 296.2
& 8.98
& 1.27 \\

Fill & PointNav
& 50.8\%
& .284
& 1.917
& 244.9
& \underline{43.00\%}
& \underline{.257}
& \underline{1.928}
& \textbf{219.3}
& 8.33
& 3.31 \\

\addlinespace

Random & FMM
& 51.0\%
& .228
& 2.409
& 249.7
& 16.50\%
& .076
& 3.852
& 314.0
& 10.84
& .56 \\

Random & A$^*$
& 35.7\%
& .159
& 2.996
& 314.0
& 23.00\%
& .097
& 3.602
& 315.0
& 9.39
& 1.11 \\

Random & PointNav
& 36.2\%
& .215
& 2.698
& 298.2
& 35.50\%
& .199
& 2.431
& 287.5
& \underline{7.40}
& .61 \\

\addlinespace

GPT-4o$^\dagger$ & FMM
& 58.0\%
& .264
& 2.044
& 222.6
& 26.80\%
& .164
& 2.964
& 291.89
& 12.6983
& \textbf{.3532} \\

GPT-4o$^\dagger$ & A$^*$
& 36.5\%
& .200
& 3.497
& 299.7
& 30.77\%
& .160
& 2.838
& 276.82
& \textbf{6.5875}
& 1.1578 \\

GPT-4o$^\dagger$ & PointNav
& 58.0\%
& \textbf{.314}
& \textbf{1.575}
& 240.5
& \textbf{49.00\%}
& \textbf{.294}
& \textbf{1.859}
& \underline{221.95}
& 8.1944
& 1.6896 \\

\midrule

\multicolumn{12}{l}{\textit{PersonNav}} \\

Nearest & FMM
& 46.5\%
& .279
& 6.658
& 294.1
& 11.50\%
& .082
& 8.473
& 335.1
& 15.42
& 1.04 \\

Nearest & A$^{*\dagger}$
& 25.0\%
& .154
& 8.446
& 366.9
& 17.69\%
& .124
& 8.094
& 338.4
& 15.81
& 1.31 \\

Nearest & PointNav
& 37.8\%
& .252
& 6.878
& 332.8
& 46.00\%
& .330
& 6.500
& 266.7
& 12.85
& 2.44 \\

\addlinespace

Co-UT & FMM
& 48.5\%
& .269
& 6.195
& 287.8
& 13.00\%
& .094
& 8.453
& 348.1
& 15.89
& \underline{.65} \\

Co-UT & A$^*$
& 25.5\%
& .162
& 8.172
& 364.9
& 16.50\%
& .118
& 8.765
& 342.8
& 16.34
& 1.53 \\

Co-UT & PointNav
& 42.0\%
& .260
& 6.340
& 302.2
& \underline{50.50\%}
& \textbf{.353}
& \underline{6.221}
& \underline{238.3}
& \underline{11.64}
& 2.83 \\

\addlinespace

Fill & FMM
& 52.5\%
& .287
& \textbf{5.234}
& 276.8
& 13.00\%
& .095
& 8.482
& 334.5
& 14.68
& .82 \\

Fill & A$^{*\dagger}$
& 28.2\%
& .175
& 7.765
& 360.6
& 8.84\%
& .063
& 8.536
& 376.0
& 16.86
& 1.00 \\

Fill & PointNav
& 51.2\%
& .305
& \underline{5.349}
& \underline{272.4}
& 49.50\%
& .340
& 6.241
& 253.3
& 11.98
& 2.37 \\

\addlinespace

Random & FMM
& 47.8\%
& .266
& 5.930
& 285.8
& 17.00\%
& .109
& 8.367
& 338.7
& 13.39
& .89 \\

Random & A$^*$
& 30.5\%
& .168
& 7.162
& 356.4
& 16.00\%
& .106
& 8.113
& 330.2
& 14.75
& 2.50 \\

Random & PointNav
& 40.0\%
& .250
& 6.413
& 315.6
& 43.00\%
& .312
& 7.341
& 287.4
& 12.21
& 1.20 \\

\addlinespace

GPT-4o$^\dagger$ & FMM
& \underline{57.5\%}
& \underline{.359}
& 6.205
& 274.3
& 19.75\%
& .126
& 10.557
& 351.15
& 15.5696
& \textbf{.1758} \\

GPT-4o$^\dagger$ & A$^*$
& 22.5\%
& .154
& 8.696
& 382.5
& 13.21\%
& .126
& 12.025
& 304.53
& \textbf{11.1868}
& 1.8587 \\

GPT-4o$^\dagger$ & PointNav
& \textbf{59.0\%}
& \textbf{.380}
& 5.688
& \textbf{264.2}
& \textbf{54.00\%}
& \underline{.346}
& \textbf{6.187}
& \textbf{227.64}
& 14.7305
& 3.1849 \\

\bottomrule
\end{tabular}

\vspace{-8pt}
\end{table*}

\begin{table*}[t]
\centering
\caption{
Overall performance of \system under dynamic fire conditions.
Results for ObjectNav (Obj.) and PersonNav (Per.) are shown
as paired subcolumns under each metric.
Higher SR and SPL are better, while lower DTG, NS,
AHE, SHER are better.
Bold and underlined values denote the best and second-best
results for each task, respectively.}
\label{tab:fire_overall}

\setlength{\tabcolsep}{2.1pt}
\renewcommand{\arraystretch}{1.05}
\small

\resizebox{\textwidth}{!}{%
\begin{tabular}{@{}ll*{6}{cc}@{}}
\toprule

\multirow{2}{*}{
  \shortstack{\textbf{Global}\\\textbf{Planner}}
}
&
\multirow{2}{*}{
  \shortstack{\textbf{Local}\\\textbf{Planner}}
}
&
\multicolumn{2}{c}{\textbf{SR} $\uparrow$}
&
\multicolumn{2}{c}{\textbf{SPL} $\uparrow$}
&
\multicolumn{2}{c}{\textbf{DTG (m)} $\downarrow$}
&
\multicolumn{2}{c}{\textbf{NS} $\downarrow$}
&
\multicolumn{2}{c}{\textbf{AHE (\%)} $\downarrow$}
&
\multicolumn{2}{c}{\textbf{SHER (/10k)} $\downarrow$}
\\

\cmidrule(lr){3-4}
\cmidrule(lr){5-6}
\cmidrule(lr){7-8}
\cmidrule(lr){9-10}
\cmidrule(lr){11-12}
\cmidrule(lr){13-14}

& &
\textit{Obj.} & \textit{Per.} &
\textit{Obj.} & \textit{Per.} &
\textit{Obj.} & \textit{Per.} &
\textit{Obj.} & \textit{Per.} &
\textit{Obj.} & \textit{Per.} &
\textit{Obj.} & \textit{Per.}
\\

\midrule

Nearest & FMM
& .420 & .325
& .178 & .187
& 2.672 & 7.698
& 272.8 & 303.8
& 9.1970 & 13.2260
& \underline{.6256} & 1.8496
\\

Nearest & A$^*$
& .370 & .330
& .177 & .192
& 3.299 & 7.857
& 271.4 & 291.1
& 6.4345 & 13.5150
& 1.3124 & 2.0468
\\

Nearest & PointNav
& .480 & .385
& .266 & .255
& 2.317 & 7.066
& 258.9 & 299.3
& 8.7210 & 11.9085
& 1.2444 & 1.0200
\\

\addlinespace[2pt]

Co-UT & FMM
& .395 & .370
& .164 & .224
& 2.958 & 7.597
& 282.4 & 307.1
& 7.5140 & 14.5010
& .9044 & 1.1628
\\

Co-UT & A$^*$
& .425 & .345
& .216 & .217
& 2.779 & 7.975
& 252.1 & 300.1
& 9.9535 & 13.1240
& 1.4824 & 1.5844
\\

Co-UT & PointNav
& .515 & .405
& \underline{.277} & .247
& 2.273 & 6.986
& 247.4 & 289.3
& 8.7975 & 10.7780
& .8228 & \underline{.8840}
\\

\addlinespace[2pt]

Fill & FMM
& .330 & .320
& .159 & .175
& 2.773 & 7.843
& 260.7 & 313.5
& 8.1770 & 12.7415
& 1.5028 & 1.2444
\\

Fill & A$^*$
& .425 & .340
& .203 & .206
& 2.398 & 8.048
& 254.1 & 304.1
& 9.3075 & 13.3960
& 1.4688 & 1.7340
\\

Fill & PointNav
& .475 & .410
& .258 & .252
& \underline{2.048} & \underline{6.585}
& \underline{242.5} & 281.1
& 6.7575 & 11.0075
& .8432 & 1.0268
\\

\addlinespace[2pt]

Random & FMM
& .350 & .360
& .153 & .197
& 3.109 & 7.606
& 272.7 & 292.1
& 8.1430 & 13.5745
& 1.9924 & 2.0400
\\

Random & A$^*$
& .400 & .350
& .190 & .197
& 2.970 & 7.535
& 260.9 & \underline{280.0}
& 7.2590 & 13.1070
& 1.5640 & 2.4888
\\

Random & PointNav
& .385 & .345
& .224 & .233
& 2.767 & 7.492
& 282.1 & 300.5
& 9.7750 & 13.5660
& 1.3260 & 1.7000
\\

\addlinespace[2pt]

GPT-4o & FMM
& \underline{.550} & \underline{.535}
& .254 & \underline{.336}
& 2.136 & 6.640
& \textbf{229.53} & 281.99
& 10.7950 & 13.2345
& \textbf{.2380} & \textbf{.1224}
\\

GPT-4o & A$^*$
& .360 & .215
& .196 & .151
& 3.567 & 9.029
& 305.69 & 390.15
& \underline{5.6015} & \textbf{9.5115}
& .7888 & 1.2648
\\

GPT-4o & PointNav
& \textbf{.570} & \textbf{.585}
& \textbf{.312} & \textbf{.377}
& \textbf{1.603} & \textbf{5.738}
& 245.31 & \textbf{269.49}
& \textbf{5.4655} & \underline{9.8345}
& 1.1696 & 2.0128
\\

\bottomrule
\end{tabular}%
}
\end{table*}

\end{document}